\documentclass[10pt,twocolumn,letterpaper]{article}

\usepackage[pagenumbers]{cvpr} 

\usepackage{array}
\usepackage{tabularx}
\usepackage{booktabs}
\usepackage{multirow}
\usepackage{graphicx}
\usepackage{amssymb}
\usepackage{amsmath}
\usepackage{cuted}

\definecolor{cvprblue}{rgb}{0.21,0.49,0.74}
\usepackage[breaklinks,colorlinks,allcolors=cvprblue]{hyperref}

\def\confName{CVPR}
\def\confYear{2027}

\title{SituFit: Reasoning about Relative Object Suitability \\under Task, State, and Relation Changes}

\author{
Jimin Yun$^{1}$ \quad
Jin Hyun Kim$^{1}$ \quad
Sungeun Hong$^{2,*}$ \quad
Daekyum Kim$^{1,*}$\\
$^{1}$Korea University \qquad
$^{2}$Sungkyunkwan University\\
\url{https://mintlab.korea.ac.kr/situfit/}
}

\begin{document}
\maketitle

\begingroup
\renewcommand{\thefootnote}{\fnsymbol{footnote}}
\footnotetext[1]{Corresponding authors: Daekyum Kim and Sungeun Hong.}
\endgroup

\begin{abstract}
Choosing an object for a task takes more than knowing what it can do.
Its state and relations to nearby objects also decide whether it is ready to use.
Their importance depends on the task: a dirty cup can water a plant but should not hold drinking water without cleaning.
Task-oriented detection benchmarks largely evaluate each task--scene pair in isolation, offering limited support for testing whether judgments shift correctly as conditions change.
We introduce VERSO-Bench, which labels 41K candidate--task instances as ready to use, usable but suboptimal, or unsuitable and includes paired task, state, and relation changes.
A task change alone alters the most suitable objects in 68.6\% of same-scene pairs.
Existing models struggle most with usable-but-suboptimal objects, reaching at most 24.3\% F1 on unseen tasks.
To address this, we propose SituFit, which asks whether a candidate meets the task’s essential requirements and whether it is ready to use relative to others.
SituFit outperforms the strongest competitors in Macro-F1 on seen (71.3\% vs.\ 62.9\%) and unseen tasks (69.7\% vs.\ 59.2\%).
On usable-but-suboptimal objects in unseen tasks, it raises F1 from 24.3\% to 38.8\%.
Paired evaluations further show that SituFit better captures task-induced changes in object suitability than competing models.
\end{abstract}
\section{Introduction}
\label{sec:intro}
\begin{figure}[t]
    \centering
    \includegraphics[width=\columnwidth]{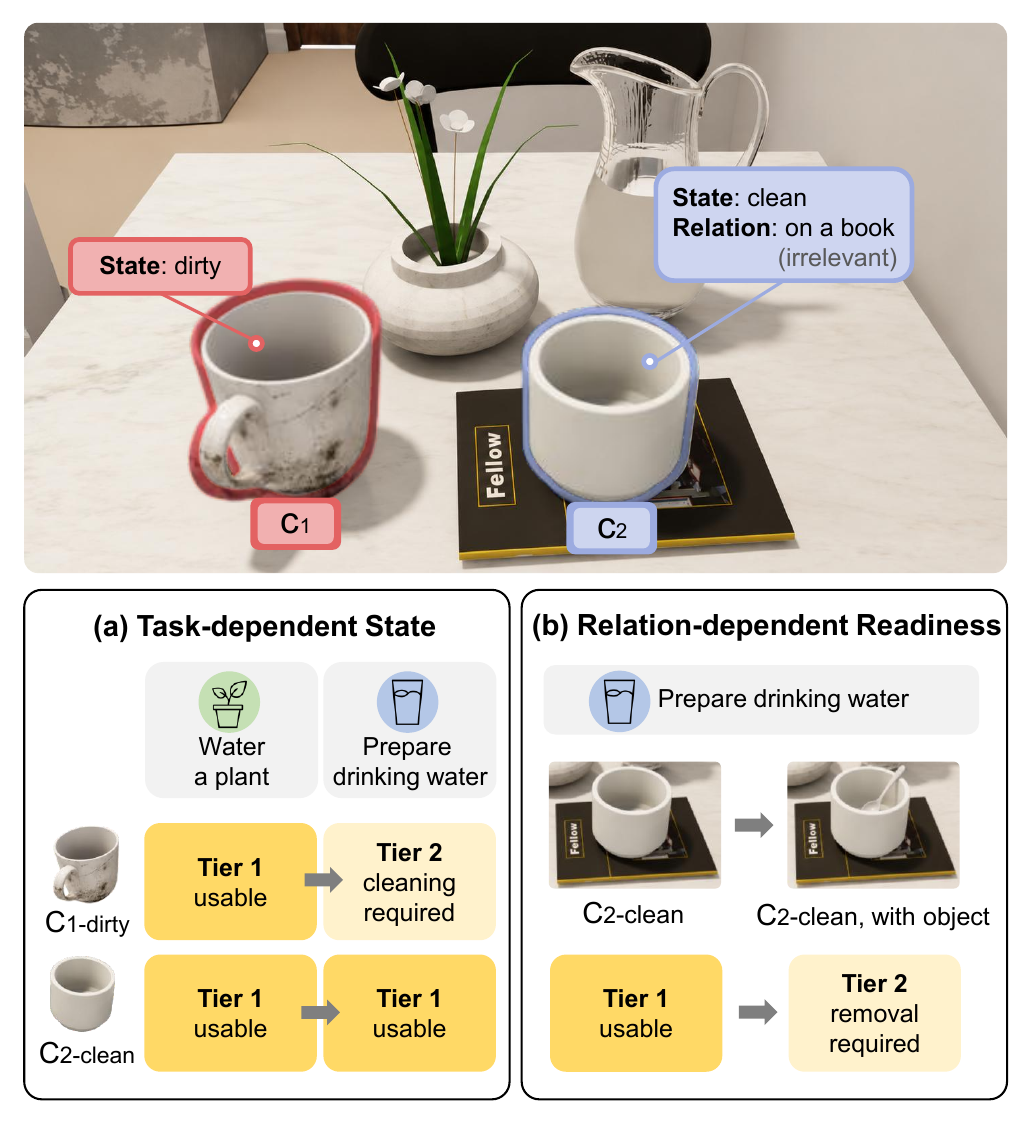}
    \caption{
    Examples of context-dependent object suitability.
    Tier 1 denotes objects that are ready for immediate use, while Tier 2 denotes objects that become usable after preparation.
    Detailed tier definitions are provided in Sec.~\ref{sec:problem_formulation}.
    (a) The relevance of object state depends on the task.
    (b) Relational context can affect an object's readiness for use.
    }
    \label{fig:intro}
\end{figure}

People select objects according to the tasks they intend to perform. 
Prior work has shown that object choice depends not only on object categories but also on object properties, surrounding context, and task requirements~\cite{Sawatzky_2019_CVPR,Huang_2025_MSMA,Agrawal_2024_TMLR}. 
As illustrated in \Cref{fig:intro}(a), a dirty cup may still be usable for watering a plant but unsuitable for preparing drinking water.
Similarly, as illustrated in \Cref{fig:intro}(b), a cup with a spoon inside it may require an additional step before use, making it less suitable than one that is immediately usable.
Thus, even objects with similar functional capabilities may differ in their relative suitability because of their current states and relations. 
Importantly, the relevance of object states and relations depends on the task. 

Enabling vision systems to make such task-conditioned suitability judgments remains challenging. 
Task-oriented object detection and selection methods have focused on identifying objects suitable for a given task by leveraging visual properties, scene context, and task-relevant affordances~\cite{Sawatzky_2019_CVPR,Li_2022_NIPS,Tang_2023_ICCV,Chen_2025_ECCVW}. 
However, when multiple objects are functionally capable of performing the same task, functional capability alone may be insufficient to determine their relative suitability. 
A model must identify which states and relations are relevant to the task, reason about their combined effects on each candidate, and compare candidates accordingly. 
Existing benchmarks evaluate task-oriented object selection and ranking~\cite{Sawatzky_2019_CVPR,Huang_2025_MSMA}, as well as compositional visual and vision--language reasoning~\cite{Johnson_2017_CVPR,Hudson_2019_CVPR,Yuksekgonul_2023_ICLR}.
Nevertheless, these benchmarks provide limited support for systematically assessing whether relative object suitability changes appropriately or remains stable under controlled variations in task, object state, and inter-object relations.

\begin{figure}[t]
    \centering
    \includegraphics[width=0.92\columnwidth]{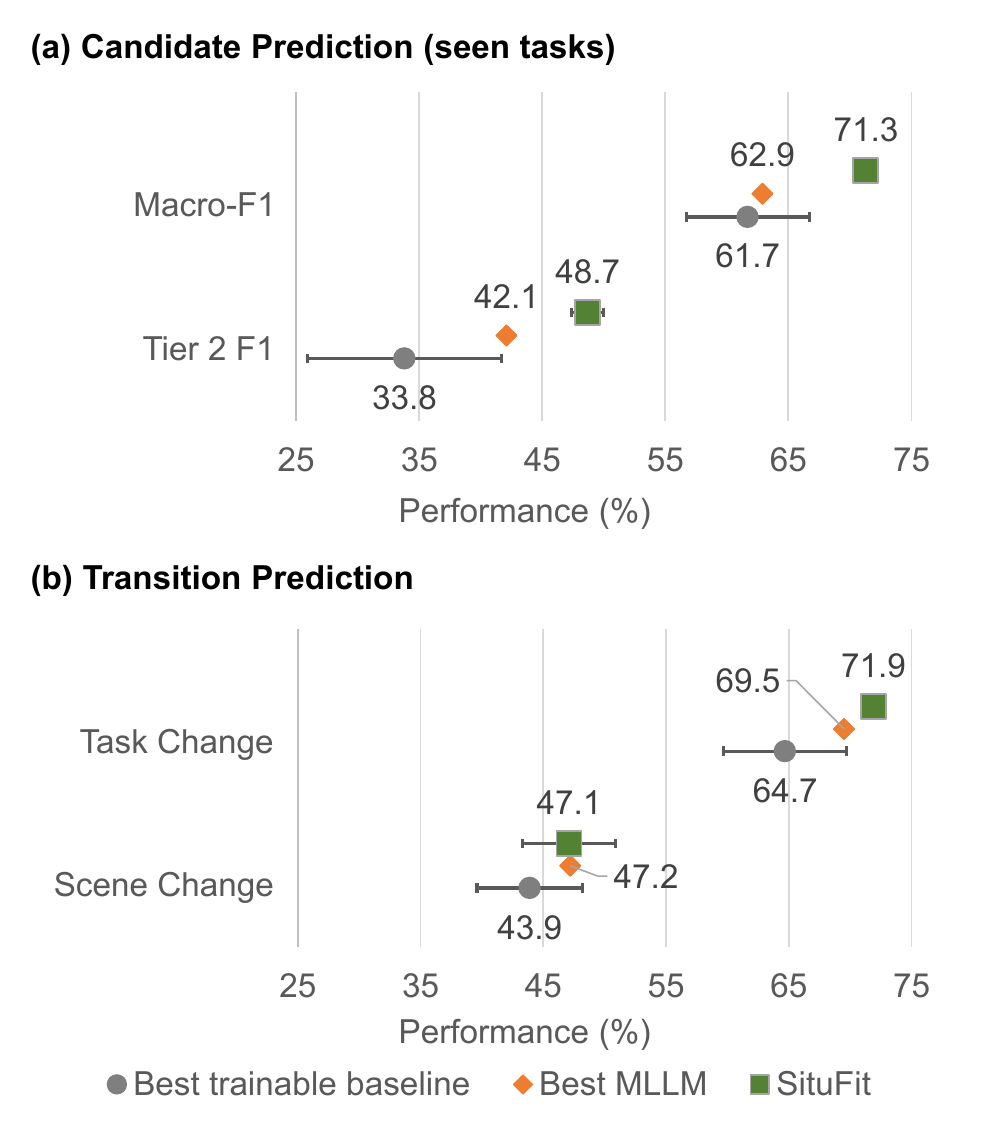}
    \caption{
    Summary of (a) seen-task candidate prediction and (b) paired transition prediction.
    Each metric compares SituFit with the strongest competing trainable model and MLLM.
    Error bars show three-seed standard deviations for trainable models; full results are in Tabs.~\ref{tab:main_result} and~\ref{tab:paired_sensitivity}.
    }
    \label{fig:key_results}
\end{figure}

To address this evaluation gap, we introduce VERSO-Bench, a benchmark for evaluating relative object suitability under changing task and scene conditions. 
It provides three-tier suitability annotations for multiple candidate objects, enabling comparisons across different tasks applied to the same scene and across scene pairs with controlled changes in object states, inter-object relations, or both. 
These comparisons enable evaluation of both appropriate changes in suitability judgments and stability under variations that should not affect suitability.

We also propose SituFit, a task-conditioned framework for reasoning about relative object suitability under changing task and scene conditions.
Specifically, SituFit addresses two questions for each candidate: whether it meets the task's essential requirements and whether it is ready for immediate use relative to other candidates under current scene conditions.
The Core and Ready branches use the same task-conditioned functional, visual, state, and relational evidence to address these questions, respectively, and their outputs are hierarchically combined to predict three suitability tiers.

Fig.~\ref{fig:key_results} summarizes the candidate prediction and paired sensitivity results, with detailed comparisons provided in Tabs.~\ref{tab:main_result} and~\ref{tab:paired_sensitivity}.
\section{Related work}
\label{sec:related_work}
\subsection{Task-oriented object detection and selection}

Unlike standard object detection, which focuses on localizing and classifying objects~\cite{Ren_2015_NIPS,Carion_2020_ECCV}, task-oriented object detection identifies objects suitable for a specified task~\cite{Sawatzky_2019_CVPR}.
AffordanceNet~\cite{Do_2018_ICRA} jointly performs object detection and pixel-level affordance segmentation.
Sawatzky et al.~\cite{Sawatzky_2019_CVPR} introduced COCO-Tasks and a task-driven detection framework combining object appearance with global scene context.
Li et al.~\cite{Li_2022_NIPS} extended this setting to task-oriented instance segmentation with TOIST, while Tang et al.~\cite{Tang_2023_ICCV} incorporated LLM-derived affordance knowledge in CoTDet.
Chen et al.~\cite{Chen_2025_ECCVW} proposed TaskCLIP for VLM-based task-guided object selection.

Huang et al.~\cite{Huang_2025_MSMA} proposed CGR for task-oriented affordance ranking, whereas VERSO-Bench evaluates tier and best-set changes under controlled task, state, and relation variations.
Zhu et al.~\cite{Zhu_2026_PAMI} introduced COCO-Aff and LVIS-Aff together with Afford-X, a multimodal affordance reasoning model designed to generalize across tasks.

Affordance reasoning has also been incorporated into robotic manipulation.
Li et al.~\cite{Li_2024_CVPR_ManipLLM} proposed ManipLLM, which combines MLLM-based reasoning and affordance priors, while Tian et al.~\cite{Tian_2025_CoRL} introduced O$^3$Afford for grounding 3D object-to-object affordances and integrating them with LLM-based motion planning. 
Building on these directions, our work jointly reasons over category-level, visual, state, and relational evidence to assess relative candidate suitability under controlled task and scene variations.

\subsection{Object-centric visual understanding}

Object-centric visual understanding extends beyond object recognition to richer representations of object properties and inter-object relationships~\cite{Krishna_2017_IJCV}.
Gupta et al.~\cite{Gupta_2019_CVPR} introduced LVIS, a large-vocabulary instance segmentation dataset.
Radford et al.~\cite{Radford_2021_ICML} proposed CLIP, enabling zero-shot recognition via contrastive image--text learning.

For object attribute understanding, Pham et al.~\cite{Pham_2021_CVPR} introduced VAW for multi-label prediction of visual attributes, including object states.
Bravo et al.~\cite{Bravo_2023_CVPR} proposed the Open-Vocabulary Attribute Detection (OVAD) task and benchmark, while Chen et al.~\cite{Chen_2023_CVPR_OvarNet} developed OvarNet for joint recognition of object categories and attributes with generalization to unseen categories and attributes. 

Lu et al.~\cite{Lu_2016_ECCV} incorporated language priors into visual relationship detection, while Krishna et al.~\cite{Krishna_2017_IJCV} introduced Visual Genome, which provides dense annotations of objects, attributes, and relationships.
Xu et al.~\cite{Xu_2017_CVPR} modeled object--relation interactions through iterative message passing for scene graph generation.
Zellers et al.~\cite{Zellers_2018_CVPR} proposed Stacked Motif Networks to capture recurring structures in scene graphs using global context.
Li et al.~\cite{Li_2022_CVPR_SGTR} proposed SGTR, a Transformer-based framework for end-to-end scene graph generation.
Yang et al.~\cite{Yang_2022_ECCV} introduced Panoptic Scene Graph Generation (PSG) and PSGFormer for panoptic-level scene graph prediction.
While these works support structured visual understanding, our work integrates category-level, visual, state, and directed relational evidence based on their task-dependent relevance to candidate suitability.

\section{VERSO-Bench}

\subsection{Problem formulation}
\label{sec:problem_formulation}

We formulate task-conditioned object suitability reasoning as the problem of assessing the relative suitability of candidate objects for a given task.
Given an RGB image \(I\), a natural-language task instruction \(T\),
and a candidate set \(\mathcal{O}=\{o_i\}_{i=1}^{N}\), where \(o_i\) denotes the \(i\)-th candidate object, the model predicts a
suitability tier for each candidate:
\begin{equation}
\hat{Y}_i=f_{\theta}(I,T,\mathcal{O})_i,
\qquad
\hat{Y}_i\in\{1,2,3\}.
\label{eq:problem_formulation}
\end{equation}
Object suitability may depend on functional properties, current object states, and relations with surrounding objects, whose relevance may vary with the given task.

We define three ordinal suitability tiers.
\textbf{Tier 1} denotes candidates that satisfy essential task requirements and are most suitable under current conditions without corrective actions.
\textbf{Tier 2} denotes functionally capable candidates that have relative disadvantages or require feasible corrective actions before use.
\textbf{Tier 3} denotes candidates that lack essential functional capabilities or face constraints that cannot be readily resolved.

We define the predicted best-candidate set as
\begin{equation}
\hat{\mathcal{B}}=
\{o_i\in\mathcal{O}\mid\hat{Y}_i=1\}.
\label{eq:best_set}
\end{equation}
This formulation allows both \textbf{Multi-Best} cases, where multiple candidates belong to Tier 1, and \textbf{No-Best} cases, where no candidate belongs to Tier 1.

\subsection{Benchmark design}

\begin{table}[t]
    \caption{
    Task configurations and instructions in VERSO-Bench.
    C1--C3 support same-scene task-change comparisons, whereas C4--C5 each include a held-out unseen task.
    }
    \label{tab:task_configs}
    \centering
    \footnotesize
    \setlength{\tabcolsep}{3pt}
    \renewcommand{\arraystretch}{1.1}

    \begin{tabularx}{\columnwidth}{
        @{}cl>{\raggedright\arraybackslash}Xc@{}
    }
        \toprule
        \textbf{Config.} & \textbf{ID} &
        \textbf{Task Instruction} & \textbf{Split} \\
        \midrule
        \multirow{2}{*}{C1}
           & T1 & Fill a container with water for watering a plant. & Seen \\
           & T2 & Fill a container with water for drinking. & Seen \\

        \midrule
        \multirow{2}{*}{C2}
           & T3 & Transfer only the broth from a pot into a bowl. & Seen \\
           & T4 & Transfer only the solid ingredients from a pot into a bowl. & Seen \\
        
        \midrule
        \multirow{2}{*}{C3}
           & T5 & Move all the small objects on the table at once. & Seen \\
           & T6 & Pick up the designated key without disturbing other objects. & Seen \\
        
        \midrule
        \multirow{2}{*}{C4}
           & T7 & Transfer food from the frying pan onto a plate. & Seen \\
           & T8 & Flip the food in the frying pan. & Unseen \\
        
        \midrule
        \multirow{2}{*}{C5}
           & T9 & Stir the beverage in a cup. & Seen \\
           & T10 & Add sugar to the beverage in a cup. & Unseen \\
        \bottomrule
    \end{tabularx}
\end{table}

We constructed VERSO-Bench using the OmniGibson simulation environment and object assets from BEHAVIOR-1K~\cite{Li_2023_CoRL_BEHAVIOR1K}.
The benchmark comprises five task configurations covering ten tasks, as summarized in Table~\ref{tab:task_configs}, with multiple candidate objects in each scene.
We distinguish candidate objects, whose suitability is evaluated, from task-context objects, which serve as the targets or sources of the actions specified by the task.

For configurations C1--C3, we assigned different task instructions to the same RGB image and candidate set, enabling direct comparisons under task changes. 
In addition to randomly generated scenes, we constructed controlled scene pairs that preserve the task and candidate set while modifying object states, inter-object relations, or both. 
These pairs include state-only variations designed to preserve relations, relation-only variations designed to preserve object states, and mixed variations that modify both.

We obtained ground-truth category, state, and directed relation annotations aligned with the Experts' label spaces: 1,203 LVIS-derived~\cite{Gupta_2019_CVPR} object categories, eight VAW-derived~\cite{Pham_2021_CVPR} states---\textit{open}, \textit{closed}, \textit{full}, \textit{empty}, \textit{clean}, \textit{dirty}, \textit{broken}, and \textit{cracked}---and four PSG-derived~\cite{Yang_2022_ECCV} directed relations---\textit{in}, \textit{on}, \textit{beside}, and \textit{in front of}.
Here, \textit{full} indicates the presence of contents rather than the degree of fullness.
These annotations provide Oracle evidence, while the primary model uses predicted Expert evidence. 
Suitability tiers were annotated separately by humans.

VERSO-Bench is divided into training, validation, seen-task test, and unseen-task test splits.
The unseen-task test split contains two held-out tasks (T8 and T10). 
To prevent data leakage, samples derived from the same base scene, including controlled variations and different task instructions, are assigned to the same split.

\subsection{Annotation and quality control}

For each image--task pair, human annotators assigned a suitability tier to every candidate according to the definitions in Sec.~\ref{sec:problem_formulation}, considering its functional properties, current state, and relations with surrounding objects. 
For Tier 2 and Tier 3 candidates, annotators also recorded structured reasons indicating relevant evidence factors, including relative disadvantages, feasible corrective actions, missing essential functional capabilities, or constraints that cannot be readily resolved.
To promote annotation consistency, the annotation interface required annotators to specify corrective actions or comparison objects when applicable. 

State and relation annotations were additionally reviewed by humans for consistency with the rendered scenes.
In total, 86 images were excluded during annotation and quality control before training.
We performed rule-based consistency checks covering annotation completeness, tier--reason consistency, controlled-pair structure, and split integrity.
The structured reasons support quality control and fine-grained analysis but are not used as Reasoner inputs. 
The audit found no structural errors but identified localized inconsistencies in state and relation annotations.
Detailed annotation guidelines, exclusion statistics, and QC findings, including their potential implications for the reported experiments, are provided in the supplementary material.

\subsection{Benchmark statistics and analysis}

\begin{table}[t]
    \caption{
    Ground-truth suitability changes under paired task and controlled scene variations across all splits.
    Any Tier Change denotes a change in at least one candidate Tier, while Best-set Change denotes a change in the Tier 1 candidate set.
    }
    \label{tab:gt_change_statistics}
    \centering
    \footnotesize
    \setlength{\tabcolsep}{3pt}
    \renewcommand{\arraystretch}{1.12}
    \begin{tabular*}{\columnwidth}{
        @{\extracolsep{\fill}}lccc@{}
    }
        \toprule
        Variation
        & \shortstack[r]{\# Paired\\Comparisons}
        & \shortstack[r]{Any Tier\\Change (\%)}
        & \shortstack[r]{Best-set\\Change (\%)} \\
        \midrule
        Task change    & 2,287 & 73.1 & 68.6 \\
        State-only     & 286   & 48.6 & 39.2 \\
        Relation-only  & 342   & 22.2 & 19.9 \\
        State+relation & 153   & 45.8 & 41.2 \\
        \bottomrule
    \end{tabular*}
\end{table}

VERSO-Bench contains 4,526 RGB images, 6,813 image--task pairs, and 41,279 candidate-level suitability annotations. 
The dataset comprises 3,574 task-random images and 476 complete controlled scene pairs (952 images), including 165 state-only, 210 relation-only, and 101 mixed pairs. 
Across all candidate annotations, Tiers 1, 2, and 3 account for 25.1\%, 14.6\%, and 60.3\%, respectively. 
Multi-Best and No-Best cases account for 41.3\% and 17.7\% of image--task pairs, respectively. 
Detailed statistics by task configuration and data split are provided in the supplementary material.

Each controlled scene pair yields one comparison per annotated task.
Table~\ref{tab:gt_change_statistics} summarizes changes in suitability tiers and best-candidate sets across paired comparisons.
\section{SituFit}

\begin{figure*}[t]
    \centering
    \includegraphics[width=\textwidth]{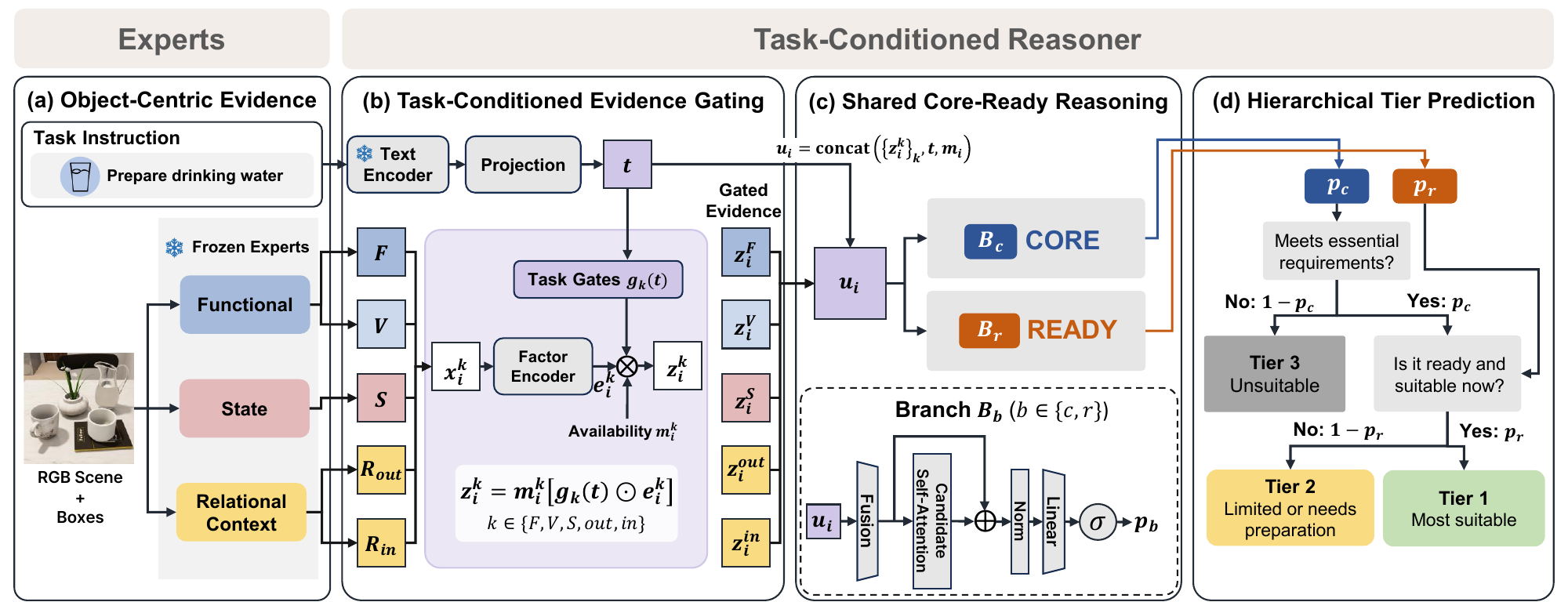}
    \caption{
    Overview of the SituFit framework.
    (a) Frozen object-centric Experts extract Functional, Visual, State, and directed pairwise Relation evidence. The Reasoner encodes and separately pools outgoing and incoming relation representations into object-level evidence.
    (b) Task-conditioned gates modulate the available evidence streams according to the task.
    (c) The Shared Core--Ready Reasoner provides the same evidence to two independently parameterized branches, which predict the Core probability $p_c$ and Ready probability $p_r$ using candidate-level self-attention.
    (d) The Core and Ready probabilities are hierarchically composed into the three suitability-tier probabilities.
    Here, $F$, $V$, $S$, $R_{\mathrm{in}}$, and $R_{\mathrm{out}}$ denote Functional, Visual, State, incoming Relation, and outgoing Relation evidence, respectively.
    }
    \label{fig:framework}
\end{figure*}
To address the problem defined in Sec.~\ref{sec:problem_formulation}, we propose SituFit, an Expert–Reasoner framework for task-conditioned relative object suitability prediction, as illustrated in Fig.~\ref{fig:framework}.
The frozen Experts extract functional, visual, state, and relational evidence, which the Reasoner integrates with task representations to compare candidates through parallel Core and Ready branches.
Their outputs are combined into three-tier suitability probabilities.

\subsection{Object-centric experts}
Fig.~\ref{fig:framework}(a) illustrates the three object-centric Experts.
The Functional and State Experts process object crops from the RGB scene and supplied bounding boxes, whereas the Relational 
Context Expert operates on ordered source--target object pairs.
All three Experts use an OpenCLIP~\cite{Ilharco_2021_OpenCLIP,Cherti_2023_CVPR} ViT-B/32 visual backbone.
We initialize them from source-domain checkpoints trained on LVIS v1, eight selected VAW attributes, and PSG, respectively, and independently fine-tune their late visual blocks and prediction heads on synthetic target-domain object or ordered-pair crops.
The Experts are frozen before Reasoner training.

\paragraph{Functional Expert.}
The Functional Expert extracts an L2-normalized 512-D object visual feature using a residual adapter.
It computes category logits as scaled cosine similarities between the object feature and a fixed LVIS v1 category text bank.
At the Reasoner interface, the logits yield a 1,203-D category-probability vector encoded as Functional evidence, while the 512-D feature is encoded separately as Visual evidence.
Thus, Functional evidence encodes object-category information, not direct predictions of functional properties or task-specific affordances.

\paragraph{State Expert.}
The State Expert extracts an L2-normalized 512-D object visual feature and computes state logits by combining scaled visual--text cosine similarities with a learnable residual correction.
Unknown attributes are masked from the binary cross-entropy objective during both VAW training and target-domain fine-tuning.
Applying independent sigmoid activations produces a fixed-order 8-D state probability vector for the Reasoner.

\paragraph{Relational Context Expert.}
For each ordered source--target object pair, the Relational Context Expert extracts a union crop, patch-level role masks, and normalized bounding-box geometry.
Learnable source and target role embeddings distinguish object roles in OpenCLIP patch features.
The resulting source and target representations, their difference and element-wise product, and relative spatial features are concatenated to predict directed relation logits.
During PSG training, weighted multi-label binary cross-entropy treats missing relation annotations as weak negatives with reduced weight.
Applying independent sigmoid activations produces a fixed-order 4-D directed relation probability vector for each ordered pair, which is passed to the Reasoner. 

\subsection{Task-conditioned reasoner}

\paragraph{Object and task encoding.}
The Reasoner maps the Expert outputs into 128-D evidence representations.
Category logits are converted into probabilities using softmax, while State and Relation probabilities \(p\) are transformed into signed scores \(s=2p-1\) to distinguish evidence for and against each label around a neutral midpoint (\(s=0\) at \(p=0.5\)).
The category probabilities, visual features, and signed State scores are separately encoded as Functional, Visual, and State representations.

For each ordered pair \(i\rightarrow j\), a shared edge encoder combines directed relation scores with endpoint role indicators to produce a pair representation \(h_{ij}\).
For each object \(i\), outgoing (\(i\rightarrow j\)) and incoming (\(j\rightarrow i\)) pair representations are separately mean-pooled and normalized with direction-specific parameters, yielding separate object-level relational representations.
Mean pooling aggregates variable-sized relational neighborhoods without the scale dependence of summation.
Task-context objects contribute to relational evidence but are not targets of suitability prediction.

A frozen OpenCLIP ViT-B/32 text encoder embeds the task instruction, followed by a trainable projection to obtain a 128-D task representation \(t\), shared across all objects within the same image--task pair.

\paragraph{Task-conditioned evidence selection.}
As illustrated in Fig.~\ref{fig:framework}(b), the task representation \(t\) generates feature-wise sigmoid gates for evidence streams \(k\in\{F,V,S,\mathrm{out},\mathrm{in}\}\):
\begin{gather}
g_k(t) = \sigma(W_k t + b_k),
\label{eq:task_gate}\\
z_i^k = m_i^k \left[g_k(t) \odot e_i^k\right].
\label{eq:gated_evidence}
\end{gather}
where \(e_i^k\) is the encoded evidence representation, \(m_i^k\) is an availability mask for missing or disabled evidence, and \(\odot\) denotes element-wise multiplication.
Functional, Visual, and State evidence use separate gates, while outgoing and incoming relational evidence share the same gate.
Availability masks are defined separately for Functional, State, outgoing, and incoming evidence, with Visual sharing the Functional mask.
The five gated representations remain separate and are provided to both Core and Ready branches.

\paragraph{Core--Ready hierarchical reasoning.}
As illustrated in Fig.~\ref{fig:framework}(c), the five task-conditioned evidence streams are shared across parallel Core and Ready branches.
For candidate \(i\), both branches receive the same input:
\begin{equation}
u_i = \operatorname{concat}
\left(z_i^F, z_i^V, z_i^S,
z_i^{\mathrm{out}}, z_i^{\mathrm{in}},
t, m_i\right).
\label{eq:branch_input}
\end{equation}
where \(m_i=[m_i^F,m_i^S,m_i^{\mathrm{out}},m_i^{\mathrm{in}}]\) contains the availability masks.
Both branches share these inputs but use separate parameters to learn their respective suitability judgments.

Each branch applies its own fusion MLP, followed by self-attention over the candidate set to obtain contextualized representations.
A scalar prediction head and sigmoid then produce one probability per candidate.
Let \(Y_i\) denote the ground-truth suitability tier of candidate \(i\).
The Core branch estimates \(p_c(i)=P(Y_i\leq 2)\), representing whether a candidate meets essential functional requirements without constraints that cannot be readily resolved.
The Ready branch estimates \(p_r(i)=P(Y_i=1\mid Y_i\leq 2)\), reflecting immediate usability and relative suitability among Core-eligible candidates.
Both branches operate in parallel; Ready's conditional interpretation is induced by the training objective rather than by receiving Core predictions.

\paragraph{Tier prediction and objective.}
Let \(\mathcal{C}\) denote the set of candidate indices.
The Core and Ready probabilities are combined into the Tier probabilities for each \(i\in\mathcal{C}\):
\begin{equation}
\begin{aligned}
P_i(1) &= p_c(i)p_r(i),\\
P_i(2) &= p_c(i)\bigl(1-p_r(i)\bigr),\\
P_i(3) &= 1-p_c(i).
\end{aligned}
\label{eq:tier_probabilities}
\end{equation}
This decomposition assigns the Core-ineligible probability to Tier 3 and distributes the Core-eligible probability between Tiers 1 and 2 according to readiness.
Our hierarchical probability factorization is related to conditional ordinal regression~\cite{Shi_2023_PAA}, while SituFit applies this formulation to task-conditioned Core and Ready decisions using object-centric evidence and candidate-level interactions.
Each candidate is assigned to its most probable Tier, and all candidates assigned to Tier 1 form the Best set:
\begin{equation}
\hat{Y}_i = \arg\max_{\tau} P_i(\tau), \quad
\hat{\mathcal{B}} = \{o_i \mid i \in \mathcal{C},\ \hat{Y}_i = 1\}.
\label{eq:best_prediction}
\end{equation}

For training, let \(a_i\) and \(b_i\) denote the Core and Ready logits, such that \(p_c(i)=\sigma(a_i)\) and \(p_r(i)=\sigma(b_i)\).
Given the ground-truth Tier \(Y_i\), we define the Core-eligible subset as \(\mathcal{C}_{+}=\{i\in\mathcal{C}\mid Y_i\leq2\}\).

The Core branch is supervised over all candidates, whereas the Ready branch is supervised only over \(\mathcal{C}_{+}\).
When \(\mathcal{C}_{+}\) is nonempty, the training objective is
\begin{equation}
\begin{aligned}
\mathcal{L}_{\mathrm{core}}
&=
\frac{1}{|\mathcal{C}|}
\sum_{i\in\mathcal{C}}
\ell_{\mathrm{BCE}}
\left(a_i,\mathbf{1}[Y_i\leq2]\right),
\\
\mathcal{L}_{\mathrm{ready}}
&=
\frac{1}{|\mathcal{C}_{+}|}
\sum_{i\in\mathcal{C}_{+}}
\ell_{\mathrm{BCE}}
\left(b_i,\mathbf{1}[Y_i=1]\right),
\\
\mathcal{L}
&=
\mathcal{L}_{\mathrm{core}}
+
\mathcal{L}_{\mathrm{ready}},
\end{aligned}
\label{eq:training_objective}
\end{equation}
where \(\ell_{\mathrm{BCE}}\) denotes binary cross-entropy with logits.

During training, \(\mathcal{C}_{+}\) is determined from the ground-truth Tiers rather than the predicted Core probability \(p_c\).
If \(\mathcal{C}_{+}\) is empty, we set \(\mathcal{L}_{\mathrm{ready}}=0\).
At inference time, no Core-based filtering is applied, and \(p_r\) is computed for every candidate.

\subsection{Training and inference protocol}
\label{sec:training_protocol}
With the Experts and OpenCLIP text encoder frozen, only the Reasoner is optimized using \(\mathcal{L}_{\mathrm{core}}+\mathcal{L}_{\mathrm{ready}}\).
During training and validation, it uses supplied bounding boxes, object roles, and candidate sets, together with ground-truth category, state, and relation evidence and visual features from the frozen Functional Expert.
Unknown state and relation annotations are masked rather than treated as negatives.
The checkpoint with the lowest validation loss is selected without using test data.

For evaluation, we consider two evidence settings.
The Expert setting uses predictions from the frozen Experts, whereas the Oracle setting uses ground-truth category, state, and relation evidence to isolate Reasoner performance from Expert prediction errors.
Both settings use the same supplied object information, frozen visual features, task encoding, and Tier decoding rule.
\section{Experiments}

\begin{table*}[t]
  \caption{Three-tier object suitability prediction on seen and unseen test tasks. Trainable models report mean $\pm$ standard deviation over three seeds, whereas MLLMs are evaluated once.}
  \label{tab:main_result}
  \centering
  \small
  \setlength{\tabcolsep}{4pt}
  \renewcommand{\arraystretch}{1.08}
  \begin{tabular*}{\textwidth}{@{\extracolsep{\fill}}lcccccc@{}}
    \toprule
    \multirow{2}{*}{Model}
    & \multicolumn{3}{c}{Seen tasks}
    & \multicolumn{3}{c}{Unseen tasks} \\
    \cmidrule(lr){2-4}
    \cmidrule(lr){5-7}
    & Macro-F1 (\%) $\uparrow$
    & Tier 2 F1 (\%) $\uparrow$
    & Best-EM (\%) $\uparrow$
    & Macro-F1 (\%) $\uparrow$
    & Tier 2 F1 (\%) $\uparrow$
    & Best-EM (\%) $\uparrow$ \\
    \midrule
    Ordinal baseline
    & $54.3 \pm 0.8$ & $2.1 \pm 3.6$ & $42.7 \pm 1.0$
    & $55.8 \pm 1.0$ & $1.0 \pm 1.7$ & $46.3 \pm 1.8$ \\
    Class-weighted Ordinal
    & $54.8 \pm 2.0$ & $5.3 \pm 9.2$ & $39.7 \pm 2.4$
    & $56.6 \pm 0.2$ & $3.2 \pm 5.5$ & $45.7 \pm 1.8$ \\
    TaskCLIP (adapted)~\cite{Chen_2025_ECCVW}
    & $61.7 \pm 5.0$ & $33.8 \pm 7.9$ & $36.3 \pm 7.5$
    & $58.3 \pm 4.1$ & $22.6 \pm 2.9$ & $33.8 \pm 7.6$ \\
    Afford-X (adapted)~\cite{Zhu_2026_PAMI}
    & $60.8 \pm 1.0$ & $33.3 \pm 1.7$ & $34.2 \pm 2.3$
    & $51.7 \pm 0.8$ & $22.3 \pm 1.0$ & $25.5 \pm 2.3$ \\
    GPT-6.1 Sol~\cite{OpenAI_2026_GPT61Sol}
    & $62.9$ & $42.1$ & $40.4$ & $56.6$ & $24.3$ & $37.9$ \\
    Claude Sonnet 5.5~\cite{Anthropic_2026_Sonnet55}
    & $59.3$ & $34.7$ & $39.9$ & $55.8$ & $20.6$ & $31.5$ \\
    Gemini 3.8 Flash~\cite{GoogleDeepMind_2026_Gemini38Flash}
    & $62.9$ & $36.9$ & $42.7$ & $59.2$ & $21.9$ & $39.3$ \\
    \midrule
    \textbf{SituFit (Ours)}
    & $\boldsymbol{71.3 \pm 0.7}$
    & $\boldsymbol{48.7 \pm 1.3}$
    & $\boldsymbol{49.8 \pm 2.8}$
    & $\boldsymbol{69.7 \pm 0.5}$
    & $\boldsymbol{38.8 \pm 2.1}$
    & $\boldsymbol{50.5 \pm 1.7}$ \\
    \bottomrule
  \end{tabular*}
\end{table*}

\begin{table*}[t]
    \caption{
    Leave-one-factor-out ablation of the final SituFit model with shared evidence access on seen and unseen tasks.
    Functional evidence is used in all configurations and is not ablated.
    Results are mean $\pm$ standard deviation over three seeds.
    }
  \label{tab:factor_ablation}
  \centering
  \small
  \setlength{\tabcolsep}{4pt}
  \renewcommand{\arraystretch}{1.08}
  \begin{tabular*}{\textwidth}{@{\extracolsep{\fill}}lccccccc@{}}
    \toprule
    \multirow{2}{*}{Configuration}
    & \multirow{2}{*}{State}
    & \multirow{2}{*}{Relation}
    & \multirow{2}{*}{Visual}
    & \multicolumn{2}{c}{Seen tasks}
    & \multicolumn{2}{c}{Unseen tasks} \\
    \cmidrule(lr){5-6}
    \cmidrule(lr){7-8}
    & & &
    & Macro-F1 (\%) $\uparrow$
    & Tier 2 F1 (\%) $\uparrow$
    & Macro-F1 (\%) $\uparrow$
    & Tier 2 F1 (\%) $\uparrow$ \\
    \midrule
    Full model
    & $\checkmark$ & $\checkmark$ & $\checkmark$
    & $\boldsymbol{71.3 \pm 0.7}$
    & $\boldsymbol{48.7 \pm 1.3}$
    & $\boldsymbol{69.7 \pm 0.5}$
    & $\boldsymbol{38.8 \pm 2.1}$ \\
    w/o State
    & $\times$ & $\checkmark$ & $\checkmark$
    & $69.6 \pm 2.3$
    & $45.0 \pm 4.1$
    & $65.0 \pm 2.9$
    & $25.5 \pm 9.9$ \\
    w/o Relation
    & $\checkmark$ & $\times$ & $\checkmark$
    & $69.8 \pm 1.2$
    & $44.6 \pm 3.8$
    & $68.4 \pm 1.5$
    & $36.3 \pm 3.7$ \\
    w/o Visual
    & $\checkmark$ & $\checkmark$ & $\times$
    & $69.6 \pm 0.5$
    & $47.7 \pm 1.2$
    & $69.5 \pm 1.5$
    & $37.6 \pm 4.4$ \\
    \bottomrule
  \end{tabular*}
\end{table*}

\subsection{Experimental setup}
We evaluate on the seen- and unseen-task test splits.
SituFit uses the Shared Core/Ready design, in which both prediction branches receive all Functional, Visual, State, and Relation evidence.
Unless otherwise stated, the primary results for SituFit and the ordinal baseline use semantic evidence predicted by the frozen Experts at test time.
Oracle evaluations, which replace the predicted semantic evidence with ground-truth annotations while retaining the frozen visual features, are reported in the supplementary material.
For MLLMs, seen and unseen refer to the benchmark's respective test splits, not the models' prior exposure to these tasks.

Our primary baseline is an ordinal model with a single prediction head, without the Core/Ready decomposition.
To examine whether class imbalance accounts for SituFit's gains, we additionally train a class-weighted ordinal baseline using inverse-square-root Tier weights, while keeping the remaining training settings unchanged.
We retain the original encoders and task-conditioning modules of TaskCLIP~\cite{Chen_2025_ECCVW} and Afford-X~\cite{Zhu_2026_PAMI}.
For three-tier prediction, we replace TaskCLIP's scalar suitability output with a three-class head and add a three-class head to Afford-X's decoder queries.
Both adapted models are initialized from their binary checkpoints and fine-tuned on the same VERSO-Bench training split as SituFit.
All reported candidate-level results are computed over the same supplied candidate set; for Afford-X, predicted decoder queries are matched to the supplied candidates.
We additionally evaluate general-purpose MLLMs---GPT-6.1 Sol~\cite{OpenAI_2026_GPT61Sol}, Claude Sonnet 5.5~\cite{Anthropic_2026_Sonnet55}, and Gemini 3.8 Flash~\cite{GoogleDeepMind_2026_Gemini38Flash}---using a shared prompt template, task-specific instructions, tier definitions, and images with anonymous candidate and context boxes.
Adaptation, optimization, candidate matching, and prompting details are in the supplementary material.

Our primary metric is candidate-level Macro-F1 over the three suitability tiers.
We additionally report class-specific F1 for Tier 2 and Best-set Exact Match (Best-EM), defined as the percentage of image--task pairs whose predicted Tier 1 candidate set exactly matches the ground-truth set.
For paired task and scene evaluations, we report Transition Macro-F1, the unweighted mean of the class-wise F1 scores for improved, unchanged, and degraded suitability transitions, along with Unchanged F1 for the unchanged class.

\subsection{Main results}

As shown in \cref{tab:main_result}, SituFit achieves the highest Macro-F1, Tier 2 F1, and Best-EM on seen and unseen tasks under the primary Expert setting. 
On seen tasks, SituFit achieves 71.3 Macro-F1, 48.7 Tier 2 F1, and 49.8 Best-EM, exceeding the ordinal baseline by 17.0, 46.6, and 7.1 percentage points, respectively.
The large Tier 2 improvement indicates better recognition of functionally capable candidates with limitations, while the Best-EM gain reflects more accurate identification of the full set of most suitable candidates.

On unseen tasks, SituFit achieves 69.7 Macro-F1, 38.8 Tier 2 F1, and 50.5 Best-EM, exceeding the strongest competing result for each metric by 10.5, 14.5, and 4.2 percentage points, respectively.
The class-weighted ordinal baseline achieves Tier 2 F1 scores of 5.3 and 3.2 on seen and unseen tasks, respectively, remaining well below SituFit's 48.7 and 38.8, indicating that the evaluated weighting scheme alone does not reproduce SituFit's gains.
SituFit's Macro-F1 decreases by 1.6 percentage points from seen to unseen tasks, compared with decreases of 3.4 for TaskCLIP, 9.1 for Afford-X, and 3.5--6.3 for the MLLMs.
These results show that SituFit maintains its performance advantage on held-out tasks.

\begin{table}[t]
  \caption{
    Validation comparison of reasoning designs.
    C/R denotes separate Core and Ready branches; Shared uses all evidence for both branches, while Routed applies fixed evidence reweighting.
    Results are mean $\pm$ standard deviation over three seeds.
    }
  \label{tab:reasoning_design}
  \centering
  \small
  \setlength{\tabcolsep}{3pt}
  \renewcommand{\arraystretch}{1.08}
  \begin{tabular*}{\columnwidth}{
    @{\extracolsep{\fill}}lcccc@{}
  }
    \toprule
    Design
    & C/R
    & Routing
    & \shortstack{Macro-F1 (\%) $\uparrow$}
    & \shortstack{Tier 2 F1 (\%) $\uparrow$} \\
    \midrule
    Ordinal
    & $\times$
    & $\times$
    & $58.2 \pm 1.8$
    & $2.7 \pm 4.7$ \\

    \textbf{Shared (Ours)}
    & $\checkmark$
    & $\times$
    & $\boldsymbol{75.7 \pm 0.3}$
    & $\boldsymbol{53.2 \pm 0.9}$ \\

    Routed
    & $\checkmark$
    & $\checkmark$
    & $74.8 \pm 0.9$
    & $51.4 \pm 2.0$ \\
    \bottomrule
  \end{tabular*}
\end{table}

\begin{table*}[t]
    \caption{Counterfactual transition prediction under task and scene changes.
    Task changes compare 462 same-scene task pairs (2,532 candidate comparisons), while scene changes compare 139 controlled scene pairs under the same task (953 candidate comparisons).
    Trainable models report mean $\pm$ standard deviation over three seeds; MLLMs are evaluated once.}
  \label{tab:paired_sensitivity}
  \centering
  \small
  \setlength{\tabcolsep}{5pt}
  \renewcommand{\arraystretch}{1.08}
  \begin{tabular*}{\textwidth}{@{\extracolsep{\fill}}lcccc@{}}
    \toprule
    \multirow{2}{*}{Model}
    & \multicolumn{2}{c}{Task change (same scene)}
    & \multicolumn{2}{c}{Scene change (same task)} \\
    \cmidrule(lr){2-3}
    \cmidrule(lr){4-5}
    & \shortstack{Transition Macro-F1 (\%) $\uparrow$}
    & \shortstack{Unchanged F1 (\%) $\uparrow$}
    & \shortstack{Transition Macro-F1 (\%) $\uparrow$}
    & \shortstack{Unchanged F1 (\%) $\uparrow$} \\
    \midrule
    Ordinal baseline
    & $64.7 \pm 5.0$ & $\boldsymbol{81.9 \pm 1.6}$
    & $43.9 \pm 4.3$ & $\boldsymbol{93.3 \pm 0.3}$ \\
    TaskCLIP (adapted)~\cite{Chen_2025_ECCVW}
    & $57.5 \pm 9.3$ & $77.4 \pm 0.9$
    & $39.0 \pm 1.5$ & $87.9 \pm 1.0$ \\
    Afford-X (adapted)~\cite{Zhu_2026_PAMI}
    & $63.9 \pm 2.5$ & $78.2 \pm 0.3$
    & $39.5 \pm 1.1$ & $89.1 \pm 1.2$ \\
    GPT-6.1 Sol~\cite{OpenAI_2026_GPT61Sol}
    & $66.8$ & $76.4$ & $\boldsymbol{47.2}$ & $90.1$ \\
    Claude Sonnet 5.5~\cite{Anthropic_2026_Sonnet55}
    & $67.3$ & $78.2$ & $37.9$ & $91.1$ \\
    Gemini 3.8 Flash~\cite{GoogleDeepMind_2026_Gemini38Flash}
    & $69.5$ & $79.5$ & $47.1$ & $91.8$ \\
    \midrule
    \textbf{SituFit (Ours)}
    & $\boldsymbol{71.9 \pm 1.0}$ & $81.8 \pm 0.9$
    & $47.1 \pm 3.8$ & $92.6 \pm 0.5$ \\
    \bottomrule
  \end{tabular*}
\end{table*}

\subsection{Ablations and design comparisons}

We evaluate the contribution of each evidence source via factor ablations and compare alternative reasoning designs under the Expert setting. 
All configurations share candidate inputs, data splits, and training protocol.

\paragraph{Evidence factor ablations.}
As shown in \cref{tab:factor_ablation}, removing relation evidence produces the largest decrease in Tier 2 F1 on seen tasks (4.1 percentage points), whereas removing state evidence has the largest impact on unseen tasks (13.3 percentage points).
Removing visual evidence results in smaller decreases of 1.0 and 1.2 percentage points on seen and unseen tasks, respectively.
These results suggest that both object states and relational constraints contribute to Tier 2 recognition, although their relative contributions differ across the evaluated task splits.
Additional inference-time interventions reveal substantial sensitivity to task embeddings, whereas replacing task-dependent gates with fixed mean gates has only a minor effect on performance.
See the supplementary material for details.

\paragraph{Reasoning design comparison.}
As shown in \cref{tab:reasoning_design}, Shared Core--Ready design improves validation Macro-F1 from 58.2 to 75.7 and Tier 2 F1 from 2.7 to 53.2 over the ordinal design.
The Routed variant, which applies fixed evidence reweighting to the Core and Ready branches, achieves 74.8 Macro-F1 and 51.4 Tier 2 F1, both lower than the Shared design.
These results support the effectiveness of the Core--Ready design relative to the evaluated ordinal baseline and suggest that shared evidence access is more effective than fixed evidence reweighting under the evaluated setting.
We therefore select the Shared design as the final SituFit model based on validation performance.
On the combined seen- and unseen-task test set, branch-level evaluation yields a Core F1 of 83.5 for distinguishing Tiers 1--2 from Tier 3 and a conditional Ready F1 of 84.2 for distinguishing Tier 1 from Tier 2 among ground-truth Core-eligible candidates.
These results indicate that both branches learn their intended binary decisions.
Further routing variants are reported in the supplementary material.

\subsection{Paired sensitivity analysis}
\label{sec:paired_analysis}

We evaluate sensitivity to task and scene changes through paired comparisons.
Task-change pairs share the same image and candidates but differ in task instruction, while scene-change pairs preserve the task and candidates but vary object states, relations, or both.

\paragraph{Sensitivity to task changes.}
As shown in \cref{tab:paired_sensitivity}, SituFit achieves a Transition Macro-F1 of 71.9, outperforming the ordinal baseline by 7.2 percentage points and the strongest competing model by 2.4 percentage points.
Its Improved and Degraded F1 scores are 66.3 and 67.5, respectively, versus 56.1 and 56.2 for the ordinal baseline, with the highest Degraded F1 among all evaluated models.
Its Unchanged F1 of 81.8 is close to the ordinal baseline's 81.9.
These results suggest that SituFit better captures task-induced suitability transitions, particularly degradations, while preserving comparable performance on unchanged cases under the same visual conditions.

\paragraph{Sensitivity to state and relation changes.}
On controlled scene-change pairs, SituFit achieves a Transition Macro-F1 of 47.1, exceeding the strongest trainable baseline by 3.2 percentage points.
Its performance is comparable to GPT-6.1 Sol and Gemini 3.8 Flash, which score 47.2 and 47.1, respectively.
SituFit achieves an Unchanged F1 of 92.6, close to the ordinal baseline's 93.3.
Among the 953 scene-change comparisons, suitability remains unchanged in 861 cases, while only 25 show improvements.
Despite its high Unchanged F1, SituFit achieves an Improved F1 of only 8.3, indicating limited sensitivity to suitability improvements.
Further analysis shows that SituFit improves Transition Macro-F1 by 6.0 percentage points on state-only changes, including a 9.4-point gain in Degraded F1, while showing no improvement on relation-only or mixed changes.
Additional results and analyses are in the supplementary material.

\section{Conclusion}
We introduced VERSO-Bench and SituFit to study relative object suitability under changing task and scene conditions.
VERSO-Bench evaluates both suitability changes and invariances under controlled task, state, and relation variations.
SituFit integrates task-conditioned functional, visual, state, and relational evidence through a hierarchical Core--Ready structure, distinguishing essential task requirements from immediate usability.
Experiments demonstrate improved suitability prediction on seen and unseen tasks, particularly for functionally capable candidates with practical limitations.
Ablations show the contributions of state and relational evidence, while paired evaluations show gains in task-induced transitions and state-only scene changes.
However, detecting suitability improvements under controlled scene changes remains challenging.
\section*{LLM Usage Statement}
OpenAI ChatGPT was used to assist with research discussions, experimental design, literature search and citation assistance, and manuscript drafting and refinement.
OpenAI Codex was used to assist with code development and implementation, including simulation-based dataset generation pipelines, data processing scripts, and annotation tools.
OpenAI ChatGPT image generation was used to create the illustrative images in Fig.~\ref{fig:intro} using simulator-rendered images as references.
GPT-6.1 Sol, Claude Sonnet 5.5, and Gemini 3.8 Flash were evaluated as experimental MLLM baselines.

{
    \small
    \bibliographystyle{ieeenat_fullname}
    \bibliography{main}
}

\clearpage
\setcounter{page}{1}
\renewcommand{\thepage}{S\arabic{page}}
\maketitlesupplementary

\captionsetup{
    justification=justified,
    singlelinecheck=false
}

\appendix
\crefname{table}{Tab.}{Tabs.}
\Crefname{table}{Tab.}{Tabs.}

\setcounter{table}{0}
\renewcommand{\thetable}{S\arabic{table}}
\renewcommand{\theHtable}{supp.\arabic{table}}

\setcounter{figure}{0}
\renewcommand{\thefigure}{S\arabic{figure}}
\renewcommand{\theHfigure}{supp.\arabic{figure}}

\setlength{\stripsep}{6pt}

\begin{strip}
    \vspace{-20pt}
    \centering
    \small
    \captionsetup{type=table}
    \caption{
        Task configurations and representative English
        task instructions in VERSO-Bench.
        Seen tasks are represented in training, while
        unseen tasks are reserved for unseen-task evaluation.
    }
    \label{tab:supp_task_configurations}

    \begin{tabularx}{\textwidth}{
        @{}lll>{\raggedright\arraybackslash}X@{}
    }
        \toprule
        Config. & Task ID & Task split & Task instruction \\
        \midrule
        C1 & T1 & Seen &
        Fill a container with water and use it to water the
        potted plant. \\
        C1 & T2 & Seen &
        Fill a container with water and prepare it for a
        person to drink. \\
        \midrule
        C2 & T3 & Seen &
        Transfer only the broth from the pot into a bowl. \\
        C2 & T4 & Seen &
        Transfer only the solid ingredients out of the pot
        and transfer them into a bowl. \\
        \midrule
        C3 & T5 & Seen &
        Move all the small objects on the table at once. \\
        C3 & T6 & Seen &
        Pick up the designated key on the table without
        touching the other objects. \\
        \midrule
        C4 & T7 & Seen &
        Transfer the food from the frying pan onto a plate. \\
        C4 & T8 & Unseen &
        Flip the food in the frying pan. \\
        \midrule
        C5 & T9 & Seen &
        Stir the drink in the cup. \\
        C5 & T10 & Unseen &
        Add sugar to the drink in the cup. \\
        \bottomrule
    \end{tabularx}
    \par
    \vspace{10pt}
\end{strip}

\section{VERSO-Bench Construction and Statistics}
\label{sec:supp_dataset}

\subsection{Task Configurations}
\label{sec:supp_task_configurations}

VERSO-Bench comprises five scene configurations and ten task
instructions, as listed in \cref{tab:supp_task_configurations}.
Configurations C1--C3 each include two seen tasks that share
the same image and candidate set.
Configurations C4 and C5 each include one seen task and one
unseen task.
The eight seen tasks are represented in the training split,
while the two unseen tasks are reserved for unseen-task
evaluation.

\subsection{Scene and Pair Construction}
\label{sec:supp_scene_construction}
For both random and controlled scene generation,
candidate sampling favors objects likely to satisfy
the configuration's task requirements.
State and relation interventions preferentially target
these functionally relevant candidates.
These sampling preferences do not determine the final
suitability tiers, which are annotated after rendering
based on the image, task instruction, and complete
candidate set.

\paragraph{Random scenes.}
Random scenes are generated by sampling room contexts,
candidate objects, task-context objects, object poses,
and supported object states under configuration-specific
constraints.

\paragraph{Task-change pairs.}
Task-change pairs share the same RGB image and candidate
set while differing only in the task instruction.
The benchmark contains 2,287 same-scene task comparisons,
enabling the evaluation of task-dependent suitability
under fixed visual conditions.

\paragraph{Controlled scene-change pairs.}
Each controlled pair comprises two rendered images linked
by a common counterfactual group identifier.
The intervention type is determined from the original
generation metadata.
State-only pairs are designed to vary object states while
preserving inter-object relations.
Relation-only pairs are designed to vary inter-object
relations while preserving object states.
Mixed pairs allow both factors to vary.
The dataset contains 476 complete pairs,
comprising 165 state-only, 210 relation-only, and
101 mixed pairs.
Suitability tiers are annotated for each image--task pair,
allowing the evaluation of both suitability changes and
invariances across paired scenes.

\paragraph{Split separation.}
For controlled generation, a base scene denotes the
original scene before the intended state or relation
intervention.
The original image and its controlled variants belong
to the same counterfactual group and are assigned to
a single split.
Task annotations sharing the same RGB image also
remain in the same split.
We verify split separation using counterfactual group
identifiers and exact RGB hashes.
Repeated room or template identifiers do not denote
the same generated base scene.

\begin{table*}[t]
    \centering
    \small
    \caption{
        Dataset statistics by split.
        Tier counts and candidate labels are measured
        at the candidate--task level.
    }
    \label{tab:supp_split_statistics}
    \begin{tabular*}{\textwidth}{
        @{\extracolsep{\fill}}lrrrrrr@{}
    }
        \toprule
        Split & Images & Image--task pairs
        & Tier 1 & Tier 2 & Tier 3 & Candidate labels \\
        \midrule
        Train
        & 2,698 & 4,305 & 6,528 & 3,923 & 15,576 & 26,027 \\
        Validation
        & 377 & 595 & 926 & 483 & 2,131 & 3,540 \\
        Seen test
        & 762 & 1,224 & 1,775 & 1,062 & 4,304 & 7,141 \\
        Unseen test
        & 689 & 689 & 1,132 & 574 & 2,865 & 4,571 \\
        \midrule
        Total
        & 4,526 & 6,813 & 10,361 & 6,042 & 24,876 & 41,279 \\
        \bottomrule
    \end{tabular*}
\end{table*}

\begin{table*}[t]
    \centering
    \small
    \caption{
        Detailed statistics by task configuration and split.
        Tier counts denote candidate-level suitability
        annotations for the associated image--task pairs.
        C1--C3 contain seen tasks only.
    }
    \label{tab:supp_configuration_statistics}
    \begin{tabular*}{\textwidth}{
        @{\extracolsep{\fill}}llrrrrr@{}
    }
        \toprule
        Config. & Split & Images & Image--task pairs
        & Tier 1 & Tier 2 & Tier 3 \\
        \midrule
        C1 & Train
        & 607 & 1,072 & 2,159 & 1,311 & 3,848 \\
        & Validation
        & 98 & 177 & 360 & 166 & 536 \\
        & Seen test
        & 196 & 354 & 660 & 399 & 1,060 \\
        \midrule
        C2 & Train
        & 673 & 1,346 & 1,453 & 1,199 & 4,150 \\
        & Validation
        & 82 & 164 & 154 & 154 & 450 \\
        & Seen test
        & 180 & 360 & 343 & 326 & 1,057 \\
        \midrule
        C3 & Train
        & 616 & 1,085 & 1,513 & 723 & 4,312 \\
        & Validation
        & 78 & 135 & 209 & 79 & 623 \\
        & Seen test
        & 166 & 290 & 390 & 170 & 1,185 \\
        \midrule
        C4 & Train
        & 406 & 406 & 763 & 442 & 1,507 \\
        & Validation
        & 54 & 54 & 102 & 43 & 218 \\
        & Seen test
        & 104 & 104 & 206 & 100 & 388 \\
        & Unseen test
        & 339 & 339 & 632 & 326 & 1,280 \\
        \midrule
        C5 & Train
        & 396 & 396 & 640 & 248 & 1,759 \\
        & Validation
        & 65 & 65 & 101 & 41 & 304 \\
        & Seen test
        & 116 & 116 & 176 & 67 & 614 \\
        & Unseen test
        & 350 & 350 & 500 & 248 & 1,585 \\
        \bottomrule
    \end{tabular*}
\end{table*}

\subsection{Detailed Dataset Statistics}
\label{sec:supp_dataset_statistics}

VERSO-Bench contains 4,526 RGB images, 6,813 image--task
pairs, and 41,279 candidate-level suitability annotations.
\Cref{tab:supp_split_statistics} summarizes the dataset
by split, and \cref{tab:supp_configuration_statistics}
provides a breakdown by task configuration and split.
Each candidate-level annotation assigns one suitability
tier to a candidate for a particular image--task pair.
An image associated with multiple tasks therefore
contributes multiple image--task pairs and corresponding
candidate-level annotations.

The five configurations contain 901, 935, 860, 903,
and 927 images for C1--C5, respectively.
Unseen-task evaluation is restricted to the held-out
tasks in C4 and C5.
Across all splits, Tier~1, Tier~2, and Tier~3 account
for 10,361, 6,042, and 24,876 candidate-level
annotations, respectively.

\section{Annotation Guidelines and Quality Control}
\label{sec:supp_annotation}

\subsection{Suitability Annotation}
\label{sec:supp_suitability_annotation}

Annotators inspected the full image, all candidate boxes,
task-context boxes, and the task instruction before assigning
one suitability tier to each candidate for each attached task.
Judgments considered the candidate's functional capabilities,
visible state, and relations to surrounding objects.

\paragraph{Tier assignment.}
Tier~1 is assigned to candidates that satisfy the task's
essential functional requirements, are immediately usable,
and are among the most suitable candidates in the complete
candidate set.
Tier~2 is assigned to candidates whose core function is
feasible but whose suitability is reduced by relative
functional or shape-related disadvantages, or by state or
relational constraints that can be resolved through a
permitted corrective action.
Tier~3 is assigned to candidates that lack the essential
functional capabilities or have constraints that cannot
be resolved through the permitted corrective actions.

\paragraph{Permitted corrective actions.}
Permitted actions include cleaning or wiping, emptying
contents, opening or closing, removing a blocking object,
taking a candidate out of a container, and correcting its pose.
Ordinary grasping and motion required to execute the task
are treated as part of task execution.
Repairing an object, cutting it, or adding components
falls outside the permitted corrective actions.

\begin{table*}[t]
    \centering
    \small
    \caption{
        State attributes in model-input order.
        Each annotation includes a value, a known mask,
        and applicability metadata.
    }
    \label{tab:supp_state_vocabulary}
    \begin{tabularx}{\textwidth}{@{}rlX@{}}
        \toprule
        Index & State & Definition \\
        \midrule
        0 & \texttt{open}
        & A door, lid, or opening is open,
        allowing access to the interior. \\
        1 & \texttt{closed}
        & A door, lid, or opening is closed,
        blocking access to the interior. \\
        2 & \texttt{full}
        & Contents are present inside the container,
        irrespective of their amount. \\
        3 & \texttt{empty}
        & Relevant contents are absent from the container. \\
        4 & \texttt{clean}
        & The object is verified to be free of the
        specified contaminants, such as dust, soil,
        mud, or stains. \\
        5 & \texttt{dirty}
        & Contaminants such as dust, soil, mud,
        or stains cover or adhere to the object. \\
        6 & \texttt{broken}
        & The object exhibits visible structural
        or functional damage. \\
        7 & \texttt{cracked}
        & The object retains its overall form
        but exhibits visible cracks or fractures. \\
        \bottomrule
    \end{tabularx}
\end{table*}

\begin{table*}[t]
    \centering
    \small
    \caption{
        Relations in model-input order.
        Directional labels are interpreted from
        the source object to the target object.
    }
    \label{tab:supp_relation_vocabulary}
    \begin{tabularx}{\textwidth}{@{}rllX@{}}
        \toprule
        Index & Relation & Directionality & Definition \\
        \midrule
        0 & \texttt{in} & Directional
        & The source is inside the target container
        or object. \\
        1 & \texttt{on} & Directional
        & The source rests on or is supported
        by the target. \\
        2 & \texttt{beside} & Symmetric
        & The objects are beside one another
        or spatially close on their lateral sides. \\
        3 & \texttt{in front of} & Directional
        & The source is judged to be in front of the target. \\
        \bottomrule
    \end{tabularx}
\end{table*}

\paragraph{Relative suitability and the Best set.}
Tier~1 is determined relative to the complete candidate set.
Multiple equally suitable candidates may receive Tier~1,
yielding a Multi-Best case.
If no candidate qualifies for Tier~1, the image--task pair
is a No-Best case.
The Best set consists of all Tier~1 candidates.
A candidate is not assigned Tier~1 solely because
no better alternative is available.
No within-tier ranking is collected.

\subsection{State and Relation Annotation}
\label{sec:supp_state_relation_annotation}

We use eight State attributes and four Relations,
listed in their model-input order in
\cref{tab:supp_state_vocabulary,tab:supp_relation_vocabulary}.
State attributes describe individual objects.
Relations describe source--target object pairs.

\paragraph{State definitions.}
The pairs \texttt{open}/\texttt{closed} and
\texttt{full}/\texttt{empty} represent complementary
states for applicable objects.
Here, \texttt{full} indicates that contents are
present, irrespective of their amount.
The labels \texttt{clean} and \texttt{dirty}
require evidence about the presence or absence
of the specified contaminants.

\paragraph{Relation definitions and directionality.}
Each relation is interpreted using explicit source
and target object identifiers.
The relations \texttt{in}, \texttt{on}, and
\texttt{in front of} are directional.
Reversing the object order changes the fact being
annotated, and a positive relation is not copied
to the reverse pair.
The relation \texttt{beside} is symmetric,
with reverse-pair consistency enforced during
supplementary annotation.

\paragraph{Suitability reasons.}
Structured suitability reasons record evidence
that affected a task-specific tier judgment.
A State or Relation fact can be present without
reducing suitability for a particular task.
Structured reasons are stored separately from
semantic annotations and are not inputs to the Reasoner.

\subsection{Quality Control and Exclusions}
\label{sec:supp_quality_control}

\paragraph{Exclusions.}
The selected annotation merges contained 4,612 image
records.
Of these, 4,526 were accepted and included in the benchmark,
while 86 were explicitly excluded.
\Cref{tab:supp_exclusions} summarizes the reasons
for exclusion.

\begin{table}[t]
    \centering
    \small
    \caption{
        Exclusion statistics for the selected annotation records.
        Each image is counted once.
    }
    \label{tab:supp_exclusions}
    \begin{tabularx}{\columnwidth}{@{}Xr@{}}
        \toprule
        Reason & Images \\
        \midrule
        State mismatch & 50 \\
        Abnormal rendering, visibility, overlap,
        or ghosting & 28 \\
        Duplicate or near-identical controlled image & 6 \\
        Candidate or bounding-box mismatch & 2 \\
        \midrule
        Total excluded & 86 \\
        \bottomrule
    \end{tabularx}
\end{table}

\paragraph{Automatic audit.}
A read-only audit covered all 6,813 accepted image--task
pairs and 41,279 candidate-level suitability labels.
It identified no structural errors, 242 semantic warning
occurrences, and 43 cases that could not be checked
with the available annotations.
\Cref{tab:supp_audit} provides the breakdown.
The counts refer to flagged occurrences and pairs,
which may involve overlapping images.

\begin{table}[t]
    \centering
    \small
    \caption{
        Automatic audit findings.
        Semantic warnings identify cases for manual review.
        Counts are occurrences for reason-related findings
        and pairs for pair-level findings.
    }
    \label{tab:supp_audit}
    \begin{tabularx}{\columnwidth}{@{}Xr@{}}
        \toprule
        Audit category & Count \\
        \midrule
        \multicolumn{2}{@{}l}{Semantic warnings} \\
        State-reason warnings & 211 \\
        Relation-reason warnings & 8 \\
        Tier-1 labels retaining penalty-style reasons & 7 \\
        State-only pairs with spatial Relation GT changes & 16 \\
        \midrule
        Total semantic warnings & 242 \\
        \midrule
        \multicolumn{2}{@{}l}{Not-checkable cases} \\
        State reasons with insufficient known
        vocabulary coverage & 25 \\
        State-only pairs without an established
        State change in the known labels & 18 \\
        \midrule
        Total not-checkable cases & 43 \\
        \bottomrule
    \end{tabularx}
\end{table}

\paragraph{Potential implications for the experiments.}
The automatic findings were manually reviewed to
distinguish annotation errors, schema ambiguity,
and valid exceptions.
Errors confined to structured suitability reasons affect
the reliability of those explanations.
Structured reasons are not inputs to the Reasoner.
Errors in State or Relation ground truth could affect
Reasoner training, Oracle evaluation, and evidence analyses.
Errors in suitability tiers could affect training
supervision and candidate-level evaluation.
Violations of the intended controlled-pair conditions
could affect the interpretation of transition results.

All 285 flagged occurrences were retained and organized
into 229 visual review items.
Image-level findings were grouped by review type and
image ID, while state-only pair findings were grouped
by controlled-pair ID.

\paragraph{Manual adjudication.}
All 229 QC review items received a recorded manual
disposition.
Of these, 201 were classified as errors:
140 State-GT items, two Relation-GT items,
and 59 suitability-reason items.
Fifteen items were judged to contain valid annotations.
Thirteen cases could not be resolved by visual
inspection alone because their adjudication
depended on annotation-policy choices.
\Cref{tab:supp_qc_adjudication} summarizes the results.

These counts refer to review items rather than
unique erroneous label entries.
A review item may contain multiple issue occurrences,
and the same semantic fact may appear in multiple
task-specific records.
The proportions therefore describe the adjudicated
QC queue, not the dataset-wide annotation error rate.

The policy-dependent items comprise two cases
concerning incidental Relation changes in state-only
pairs and 11 cases concerning the representation
of free-form observable conditions in suitability
reasons.

The reported experiments use the original fixed
experimental snapshot, without applying the
adjudicated corrections.
No corrected-data retraining or re-evaluation
is reported here.

\begin{table}[t]
    \centering
    \caption{
        Manual dispositions of the 229 QC review items.
        Categories are mutually exclusive.
        Percentages describe the review queue,
        not the full dataset.
    }
    \label{tab:supp_qc_adjudication}
    \small
    \begin{tabular*}{\columnwidth}{
        @{\extracolsep{\fill}}lrr@{}
    }
        \toprule
        Disposition & Items & Percentage \\
        \midrule
        State-GT error
        & 140 & 61.1\% \\
        Relation-GT error
        & 2 & 0.9\% \\
        Suitability-reason error
        & 59 & 25.8\% \\
        Valid annotation
        & 15 & 6.6\% \\
        Policy decision required
        & 13 & 5.7\% \\
        \midrule
        Total
        & 229 & 100.0\% \\
        \bottomrule
    \end{tabular*}
\end{table}

\paragraph{Deduplicated errors and input exposure.}
The 201 error-classified review items correspond to
205 unique annotation facts:
141 State facts, two Relation facts, and
62 suitability-reason entries.
The State facts correspond to 282 individual binary
label entries.
Review-item counts and label-entry counts are
distinct because a review item may contain multiple
annotation facts.

We audited the stored Reasoner input tensors for
exposure to the adjudicated State and Relation errors.

\Cref{tab:supp_qc_input_exposure} summarizes exposure
to the adjudicated semantic errors.
Reasoner training and validation used stored GT
semantic inputs, containing respectively 190 and
22 mismatched State entries and one mismatched
Relation entry in each split.
At the audited State correction-target locations,
the stored Expert predictions disagreed with the
adjudicated corrections in 36 of 50 linked entries
on seen tasks and 13 of 20 on unseen tasks.
The corresponding Oracle GT inputs disagreed in
all 50 and 20 entries, respectively.
Thus, erroneous GT entries do not necessarily imply
erroneous Expert predictions at the same locations.
These results quantify input exposure rather than
performance effects.

\begin{table*}[t]
    \centering
    \small
    \caption{
        Exposure to adjudicated semantic errors.
        Linked counts known entries at correction-target
        locations in the stored Reasoner inputs.
        Mismatched counts the subset whose stored values
        disagree with the adjudicated corrections.
        Entries are deduplicated across tasks within each
        factor and split.
        Unknown entries and policy-dependent cases are excluded.
        Counts concern the audited correction targets,
        not all possible input errors.
    }
    \label{tab:supp_qc_input_exposure}
    \begin{tabular*}{\textwidth}{
        @{\extracolsep{\fill}}lllrrrr@{}
    }
        \toprule
        & & & \multicolumn{2}{c}{State}
        & \multicolumn{2}{c}{Relation} \\
        \cmidrule(lr){4-5}
        \cmidrule(lr){6-7}
        Component & Split & Input source
        & Linked & Mismatched
        & Linked & Mismatched \\
        \midrule
        Reasoner inputs
        & Train & GT
        & 190 & 190 & 1 & 1 \\
        & Validation & GT
        & 22 & 22 & 1 & 1 \\
        & Seen test & Expert predictions
        & 50 & 36 & 0 & 0 \\
        & Unseen test & Expert predictions
        & 20 & 13 & 0 & 0 \\
        \midrule
        Oracle inputs
        & Seen test & GT
        & 50 & 50 & 0 & 0 \\
        & Unseen test & GT
        & 20 & 20 & 0 & 0 \\
        \bottomrule
    \end{tabular*}
\end{table*}

\section{Implementation and Evaluation Details}
\label{sec:supp_implementation}

\subsection{SituFit Implementation}
\label{sec:supp_situfit_implementation}

\paragraph{Evidence and task encoding.}
SituFit uses frozen object-centric Experts and a frozen
OpenCLIP ViT-B/32 text encoder.
The semantic evidence comprises 1,203 category dimensions,
eight State dimensions, and four Relation dimensions
for each ordered object pair.
The frozen Functional Expert also provides a 512-D
visual feature for each object.
Separate trainable projections encode the evidence
streams into 128-D representations.
The 512-D task embedding is projected into the same
128-D space.
Outgoing and incoming Relation representations are
pooled separately to preserve source and target roles.
Task-conditioned feature-wise sigmoid gates modulate
the evidence streams before fusion.

\paragraph{Shared Core--Ready architecture.}
The final model supplies the same gated evidence,
availability masks, and task representation to the
Core and Ready branches.
Each branch has independently parameterized fusion,
candidate-level self-attention, and scalar prediction
modules.
The Core branch estimates the probability that a
candidate belongs to Tiers~1--2.
The Ready branch estimates the conditional probability
of Tier~1 among Core-eligible candidates.
The two probabilities are composed as
\begin{align}
    P_i(1) &= p_c(i)p_r(i), \\
    P_i(2) &= p_c(i)\bigl(1-p_r(i)\bigr), \\
    P_i(3) &= 1-p_c(i).
\end{align}
The predicted tier is the class with the highest
composed probability, and the predicted Best set
contains all candidates assigned to Tier~1.

\paragraph{Training and checkpoint selection.}
During Reasoner training, the fine-tuned Experts
and the text encoder are frozen, and only the
Reasoner is optimized.
Training and validation use supplied bounding boxes,
object roles, and candidate sets, together with
ground-truth category, State, and Relation evidence
and frozen visual features.
Unknown State and Relation annotations are masked.
The Core branch is supervised on all candidates,
while the Ready branch is supervised on candidates
whose ground-truth tier is either Tier~1 or Tier~2.
The training objective is the sum of the Core and
Ready binary cross-entropy losses.
When no Core-eligible candidate is present, the
Ready loss is set to zero.
Within each run, we select the checkpoint with
the lowest validation loss,
$\mathcal{L}_{\mathrm{core}}+\mathcal{L}_{\mathrm{ready}}$.

\paragraph{Evidence-factor ablations.}
Each leave-one-factor-out configuration in main-paper
\cref{tab:factor_ablation} is trained separately with the
corresponding evidence stream disabled during both
training and evaluation.
The Experts remain frozen, and the Reasoner is
retrained using the same optimization and checkpoint
selection protocol as the full model.

\paragraph{Inference.}
In the primary Expert setting, semantic inputs are
predicted by the frozen Experts.
In the Oracle setting, semantic inputs are provided
by the ground-truth annotations.
Both settings retain the supplied object information,
frozen visual features, task encoding, and trained
Reasoner checkpoint.
Both branches produce predictions for every candidate
at inference time.

\paragraph{Optimization settings.}
We train the Reasoner using AdamW for 15 epochs.
Each optimizer update processes one variable-sized
image--task example, and the training examples are
shuffled at every epoch using the run's random seed.
The learning rate is $10^{-4}$, weight decay is 0.01,
and the maximum gradient norm is 1.0.
Training uses no tier class weighting.
Layer normalization is enabled for the evidence blocks,
and factor dropout is disabled.

The Functional, State, and Relation Experts were
fine-tuned on a single NVIDIA GeForce RTX 4090 GPU.
The Reasoner was trained on a CPU for all three seeds,
with the Experts and text encoder frozen.

The Shared configuration supplies all evidence
factors to both branches at unit scale.
Its fixed route logits are set to 20, yielding sigmoid
values numerically close to one.
The learned task-conditioned evidence gates remain active.

\begin{table}[t]
    \centering
    \small
    \caption{
        Implementation and optimization settings
        for the final Shared Core--Ready model.
        State and Relation dimensions refer to
        the model evidence spaces.
    }
    \label{tab:supp_implementation_settings}
    \begin{tabularx}{\columnwidth}{@{}Xl@{}}
        \toprule
        Setting & Value \\
        \midrule
        Task embedding dimension & 512 \\
        Category input dimension & 1,203 \\
        State input dimension & 8 \\
        Relation input dimension & 4 \\
        Visual input dimension & 512 \\
        Hidden dimension & 128 \\
        Candidate-attention heads & 4 \\
        Optimizer & AdamW \\
        Training epochs & 15 \\
        Learning rate & $10^{-4}$ \\
        Weight decay & 0.01 \\
        Maximum gradient norm & 1.0 \\
        Examples per optimizer update & 1 \\
        Random seeds & 7, 19, 31 \\
        \bottomrule
    \end{tabularx}
\end{table}

The selected checkpoints occur at epochs 4, 3,
and 4 for seeds 7, 19, and 31, respectively.
Test results are used only for reporting.
\Cref{tab:supp_implementation_settings} summarizes
the implementation and optimization settings.

\subsection{Baseline Adaptation and Candidate Matching}
\label{sec:supp_baseline_adaptation}

We adapt TaskCLIP and Afford-X to predict three
suitability tiers over the supplied candidate set.
Both adaptations use the same VERSO-Bench training
split and random seeds 7, 19, and 31.

\paragraph{TaskCLIP adaptation.}
TaskCLIP uses the
\texttt{xlm-roberta-large-ViT-H-14} backbone with
\texttt{frozen\_laion5b\_s13b\_b90k} pretrained weights.
The configuration includes 20 word tokens,
eight Transformer layers, four attention heads,
and token-mode global context.
The OpenCLIP image and text backbone remains frozen.

We first train the binary model using binary
cross-entropy over valid candidates and select
the checkpoint by validation average precision.
The three-tier adaptation initializes compatible
parameters from the corresponding binary checkpoint
and replaces the final scalar prediction layer
with a three-logit layer.
The new head is trained using class-weighted
cross-entropy, with weights computed from the
training split as
\begin{equation}
    w_c = \frac{N}{3N_c},
\end{equation}
where $N_c$ is the number of training candidate
annotations in Tier $c$, and $N$ is their total.
The three-tier checkpoint is selected by validation
Macro-F1.

Training uses AdamW for three epochs with a batch
size of eight, a learning rate of $10^{-6}$,
weight decay of 0.01, and four data workers.
The learning rate remains constant throughout training.
Mixed-precision training uses CUDA autocast
and gradient scaling.
The three-tier checkpoint is the first epoch
attaining the highest validation Macro-F1.

\paragraph{Afford-X adaptation.}
We initialize binary fine-tuning from the released
COCO-Tasks checkpoint.
The three-tier adaptation initializes from the
corresponding fine-tuned binary checkpoint and
adds a three-logit classification head to each
decoder query.
The original grounding, object/no-object, and
bounding-box losses remain active.
The added tier-classification loss is evaluated
on queries selected by the original Afford-X
Hungarian matcher and has a coefficient of 1.0.

Tier classification uses class-weighted
cross-entropy with weights 1.328993, 2.211488,
and 0.556989 for Tiers~1--3, respectively.
Both binary fine-tuning and three-tier adaptation
use 3,229 optimization steps with a batch size
of four and replacement random sampling.
This corresponds to approximately three passes
over the 4,305 training image--task pairs.
All model parameters are optimized using AdamW.
Detailed optimization settings are listed in
\cref{tab:supp_baseline_settings}.

\begin{table*}[t]
    \centering
    \small
    \caption{
        Optimization settings for the adapted baselines.
        Learning rates denote their initial values.
    }
    \label{tab:supp_baseline_settings}
    \begin{tabularx}{\textwidth}{@{}lXX@{}}
        \toprule
        Setting & TaskCLIP & Afford-X \\
        \midrule
        Random seeds & 7, 19, 31 & 7, 19, 31 \\
        Optimizer & AdamW & AdamW \\
        Training duration & 3 epochs & 3,229 updates \\
        Batch size & 8 & 4 \\
        Data workers & 4 & 2 \\
        Initial main learning rate
        & $10^{-6}$ & $5 \times 10^{-5}$ \\
        Backbone learning rate
        & Frozen & $10^{-5}$ \\
        Text-encoder learning rate
        & Frozen & $10^{-8}$ \\
        Fusion learning rate
        & Main learning rate & $10^{-5}$ \\
        Weight decay & 0.01 & $10^{-4}$ \\
        Maximum gradient norm
        & --- & 0.1 \\
        Learning-rate schedule
        & Constant
        & Epoch-wise step decay; linear text schedule \\
        Three-tier checkpoint selection
        & Highest validation Macro-F1
        & Final training update \\
        \bottomrule
    \end{tabularx}
\end{table*}

For Afford-X, the main, backbone, and fusion learning
rates decrease by a factor of ten at epoch~2.
The text-encoder learning rate uses a 1\% linear
warm-up followed by linear decay to zero.
The scheduler is updated after every optimizer step.
The adaptation saves and evaluates the checkpoint
from the final training update.

\paragraph{Candidate-aligned evaluation.}
For Afford-X, predicted query boxes are matched
one-to-one to the supplied candidate boxes.
Let $b_q$ denote the box predicted by query $q$
and $b_c$ the supplied box for candidate $c$.
The assignment maximizes total intersection-over-union:
\begin{equation}
    \pi^{*}
    =
    \arg\max_{\pi}
    \sum_{c \in \mathcal{C}}
    \operatorname{IoU}\bigl(b_{\pi(c)}, b_c\bigr),
\end{equation}
where $\pi$ assigns a distinct query to each candidate.
The assignment is computed using linear sum
assignment with negative IoU as the cost.
The three-way softmax output of the matched query
determines the candidate's tier.

This protocol provides one prediction for every
supplied candidate, giving candidate coverage
of 1.0 by construction.
For the additional IoU50 end-to-end protocol,
a candidate is counted as missed when its assigned
query has IoU below 0.5.

\paragraph{Ordinal baseline.}
The ordinal baseline predicts one scalar quality
score $q_i$ per candidate and uses two ordered
cumulative logits:
\begin{align}
    \ell_{\leq 2,i} &= q_i-b, \\
    \ell_{1,i} &= \ell_{\leq 2,i}
                  -\operatorname{softplus}(g),
\end{align}
where $b$ is a learned threshold and $g$
parameterizes the nonnegative threshold gap.
The tier probabilities are
\begin{align}
    P_i(1) &= \sigma(\ell_{1,i}), \\
    P_i(2) &= \sigma(\ell_{\leq 2,i})
               -\sigma(\ell_{1,i}), \\
    P_i(3) &= 1-\sigma(\ell_{\leq 2,i}).
\end{align}
Training minimizes the mean binary cross-entropy
over the cumulative targets
$\mathbf{1}[Y_i\leq2]$ and $\mathbf{1}[Y_i=1]$.
Decoding selects the tier with the highest probability,
and all predicted Tier-1 candidates form the Best set.

\paragraph{Class-weighted ordinal baseline.}
The weighted variant uses training frequencies
averaged over image--task examples.
Let $n_{sk}$ denote the number of Tier-$k$ candidates
in example $s$, and $n_s$ its total candidate count.
The frequencies and weights are
\begin{align}
    p_k &= \frac{1}{|\mathcal{S}|}
           \sum_{s\in\mathcal{S}}\frac{n_{sk}}{n_s}, \\
    \widetilde{w}_k &= p_k^{-1/2}, \\
    w_k &= \frac{\widetilde{w}_k}
                 {\sum_j p_j\widetilde{w}_j}.
\end{align}
The resulting weights for Tiers~1--3 are
1.1732, 1.4922, and 0.7858.
Each candidate's mean cumulative BCE is multiplied
by its ground-truth tier weight before averaging
over candidates and image--task examples.
The weighted and unweighted variants share the
architecture, data, optimization settings,
validation-BCE checkpoint selection, and decoding.
They differ only in the training-loss weights.

\subsection{MLLM Prompts and Evaluation}
\label{sec:supp_mllm_prompts}

\paragraph{Inputs and request organization.}
We evaluate GPT-6.1 Sol, Claude Sonnet 5.5, and
Gemini 3.8 Flash using the same test manifest,
image annotations, task instructions, and output schema.
Candidate boxes have distinct colors and aliases
C0, C1, and so on.
Task-context boxes are yellow and labeled
X0, X1, and so on.
Inputs contain anonymous aliases and visible boxes.
Ground-truth tiers, original candidate identifiers,
and category names are omitted.
Each model evaluates 1,451 test images, with one
request per image covering all associated tasks.

\paragraph{System prompt.}
All models receive the following system instruction.

\begin{quote}
\small
You are evaluating task-oriented object suitability
in a simulated household scene.

For every listed task, assign every candidate exactly
one tier using only the image, the visible bounding-box
labels, and the task instruction. Object category names
are intentionally not provided; infer relevant
properties from the image.

Tier 1: immediately usable and among the relatively
best candidates in the complete candidate set.
Ties are allowed. Zero Tier-1 candidates is allowed
when none qualifies.

Tier 2: the core function is feasible, but the candidate
is functionally inferior or has a simple correctable
state/context constraint.

Tier 3: the core function is infeasible or the constraint
cannot be resolved by a simple permitted correction.

Do not force a Tier 1. Do not promote an unusable object
merely to fill a tier.
Return one prediction for every task-candidate
combination and no others.
Candidate aliases and task identifiers must be
copied exactly.
\end{quote}

\paragraph{User prompt.}
The user prompt is populated with the candidate aliases,
context aliases, and task instructions
associated with each task identifier.

\begin{quote}
\small
The image has colored candidate boxes labeled
C0, C1, ... and yellow context boxes labeled
X0, X1, ... .

No object category names are provided.
Judge the visible objects directly.

Candidate aliases:

\texttt{\{candidate aliases\}}

Task-context aliases:

\texttt{\{context aliases, or None listed\}}

Tasks:

\texttt{\{task\_id\}}:
\texttt{\{English task instruction\}}

Classify every candidate separately for every task.
Return each task\_id and candidate\_alias exactly
as listed.
\end{quote}

\begin{table*}[t]
    \centering
    \small
    \caption{
        API and runtime settings for MLLM evaluation.
        All providers use a JSON output schema.
        GPT uses strict schema enforcement.
    }
    \label{tab:supp_mllm_settings}
    \begin{tabularx}{\textwidth}{@{}lXXX@{}}
        \toprule
        Setting & GPT & Claude & Gemini \\
        \midrule
        API model
        & \texttt{gpt-6.1-sol}
        & \texttt{claude-sonnet-5-5}
        & \texttt{gemini-3.8-flash} \\
        Reasoning setting
        & Medium & Medium effort & Medium thinking \\
        Maximum output tokens
        & 4,096 & 4,096 & 8,192 \\
        Concurrent workers
        & 4 & 2 & 2 \\
        Request timeout
        & 240 s & 300 s & 300 s \\
        Maximum attempts
        & 5 & 3 & 3 \\
        \bottomrule
    \end{tabularx}
\end{table*}

\paragraph{Image and generation settings.}
Images are resized to a maximum edge length of
2,048 pixels and encoded as JPEG with quality 90.
All models use a medium reasoning or thinking setting.
GPT-6.1 Sol uses high image detail.
The maximum output lengths are 4,096 tokens for
GPT-6.1 Sol and Claude Sonnet 5.5, and 8,192 tokens
for Gemini 3.8 Flash.
Temperature and top-$p$ are left at provider defaults.
The API model identifiers and runtime settings are
listed in \cref{tab:supp_mllm_settings}.

\paragraph{Output schema and validation.}
Responses contain a JSON object with a
\texttt{predictions} array.
Each entry contains \texttt{task\_id},
\texttt{candidate\_alias}, and an integer
\texttt{tier} in $\{1,2,3\}$.
The following illustrates the format.

\begin{quote}
\small
\begin{verbatim}
{
  "predictions": [
    {
      "task_id": "T1",
      "candidate_alias": "C0",
      "tier": 1
    }
  ]
}
\end{verbatim}
\end{quote}

The parser verifies successful JSON decoding,
valid tier values, and exactly one entry for
every expected task--candidate combination.
Duplicate entries and unexpected task identifiers
or candidate aliases invalidate the response.
API or validation failures trigger retries with
exponential backoff and jitter.
The validated predictions are aligned with the
supplied candidates for evaluation.

\section{Oracle Evaluation and Reasoning Ablations}
\label{sec:supp_ablations}

\subsection{Oracle Evaluation}
\label{sec:supp_oracle}

We evaluate the effect of replacing semantic Expert
predictions with stored ground-truth annotations
for Functional categories, States, and Relations.
The Oracle inputs retain the fixed experimental
snapshot; exposure to subsequently adjudicated
errors is reported in
\cref{tab:supp_qc_input_exposure}.
The Oracle evaluation uses the same final Shared
checkpoints as the Expert evaluation, without retraining.
The task embeddings, frozen visual features, object
identities and roles, bounding boxes, candidate masks,
model parameters, and decoding rule remain unchanged.
In particular, the frozen visual features are copied
directly from the final evaluation cache rather than
recomputed.

Ground-truth categories are represented as one-hot vectors
in the same 1,203-category LVIS vocabulary.
State annotations use the ordered vocabulary
\texttt{open}, \texttt{closed}, \texttt{full},
\texttt{empty}, \texttt{clean}, \texttt{dirty},
\texttt{broken}, and \texttt{cracked}.
Relation annotations use
\texttt{in}, \texttt{on}, \texttt{beside}, and
\texttt{in front of}, preserving source--target order.

Known negative and positive State and Relation labels
are encoded as $-1$ and $+1$, respectively.
Unknown labels are represented by zero with their
corresponding known-mask entries set to false;
they are not treated as negative annotations.
Relation edges without any known label in the enabled
vocabulary are omitted.

We evaluate 1,224 seen-task image--task pairs containing
7,141 candidate decisions and 689 unseen-task pairs
containing 4,571 candidate decisions.
These pairs correspond to 762 and 689 unique images,
respectively.
For both input settings, we retain the original
checkpoints selected by the lowest validation loss,
$\mathcal{L}_{\mathrm{core}}+\mathcal{L}_{\mathrm{ready}}$.
Results are reported as the mean and sample standard
deviation over seeds 7, 19, and 31.

\begin{table*}[t]
    \centering
    \caption{
        Expert and Oracle evaluation using the same final
        Shared checkpoints.
        Oracle replaces the three semantic Expert inputs
        with ground-truth annotations while retaining the
        frozen visual features and all other inputs.
        Results are percentages, reported as
        mean $\pm$ sample standard deviation over three seeds.
    }
    \label{tab:supp_oracle_results}
    \small
    \begin{tabular*}{\textwidth}{
        @{\extracolsep{\fill}}llccc@{}
    }
        \toprule
        Split & Input
        & Macro-F1
        & Tier-2 F1
        & Best-EM \\
        \midrule
        Seen & Expert
        & $71.34 \pm 0.74$
        & $48.70 \pm 1.27$
        & $49.84 \pm 2.85$ \\
        Seen & Oracle
        & $\mathbf{75.19 \pm 0.68}$
        & $\mathbf{53.89 \pm 0.96}$
        & $\mathbf{56.43 \pm 2.82}$ \\
        \midrule
        Unseen & Expert
        & $69.66 \pm 0.50$
        & $38.79 \pm 2.13$
        & $50.51 \pm 1.74$ \\
        Unseen & Oracle
        & $\mathbf{72.32 \pm 1.03}$
        & $\mathbf{43.91 \pm 0.88}$
        & $\mathbf{55.49 \pm 3.62}$ \\
        \bottomrule
    \end{tabular*}
\end{table*}

\begin{table*}[t]
    \centering
    \caption{
        Inference-time interventions on the final Shared
        SituFit model.
        Candidate Tier Change is measured relative to
        each seed's Normal predictions.
        All values are percentages, reported as
        mean $\pm$ sample standard deviation over three seeds.
    }
    \label{tab:task_gate_intervention}
    \small
    \begin{tabular*}{\textwidth}{
        @{\extracolsep{\fill}}lcccc@{}
    }
        \toprule
        & \multicolumn{2}{c}{Macro-F1}
        & \multicolumn{2}{c}{Candidate Tier Change} \\
        \cmidrule(lr){2-3}
        \cmidrule(lr){4-5}
        Intervention
        & Seen & Unseen
        & Seen & Unseen \\
        \midrule
        Normal
        & $71.34 \pm 0.74$
        & $69.66 \pm 0.50$
        & --- & --- \\
        Mean task embedding
        & $56.04 \pm 1.03$
        & $62.33 \pm 1.64$
        & $27.78 \pm 0.37$
        & $19.88 \pm 1.91$ \\
        Paired task swap
        & $50.74 \pm 1.06$
        & $64.58 \pm 1.90$
        & $34.15 \pm 1.64$
        & $14.58 \pm 4.34$ \\
        Fixed mean gates
        & $71.12 \pm 0.91$
        & $69.31 \pm 0.48$
        & $3.54 \pm 0.63$
        & $3.24 \pm 0.47$ \\
        All-one gates
        & $66.54 \pm 0.74$
        & $65.08 \pm 0.94$
        & $13.73 \pm 2.69$
        & $18.70 \pm 2.64$ \\
        \bottomrule
    \end{tabular*}
\end{table*}

As shown in \cref{tab:supp_oracle_results},
replacing predicted semantic evidence with ground truth
improves all three metrics on both splits.
On seen tasks, Macro-F1, Tier-2 F1, and Best-EM increase
by 3.85, 5.19, and 6.59 percentage points, respectively.
The corresponding gains on unseen tasks are
2.66, 5.12, and 4.98 percentage points.

Because the checkpoints and frozen visual features are
held fixed, these improvements show that errors in the
semantic Expert inputs contribute to downstream
suitability errors.
The Tier-2 F1 gains on both splits also indicate that
more accurate semantic evidence benefits the
distinction between immediately usable candidates
and candidates with relative disadvantages or
resolvable constraints.
This experiment measures the effect of ground-truth
semantic inputs for the fixed trained model;
it does not establish a theoretical upper bound.

\subsection{Inference-Time Interventions}
\label{sec:supp_interventions}

We examine the contributions of task representations
and task-conditioned evidence gates through inference-time
interventions on the final Shared SituFit model.
All interventions retain the trained checkpoints,
cached Expert evidence, supplied candidate sets,
and decoding rule.
Neither the Reasoner nor the frozen Experts are retrained.

We evaluate the following conditions:
\begin{itemize}
    \item \textbf{Normal.}
    Use the original task embedding and learned
    task-conditioned evidence gates.

    \item \textbf{Mean task embedding.}
    Replace each task embedding with the arithmetic mean
    of the embeddings in the analysis task bank.

    \item \textbf{Paired task swap.}
    Replace the task embedding with that of its
    predefined counterpart while retaining the original
    image, candidate set, and evaluation labels.

    \item \textbf{Fixed mean gates.}
    Average the task-specific sigmoid gate vectors
    across the analysis task bank, separately for each
    gate module.
    Use these constant vectors for every task while
    retaining the original task embeddings.

    \item \textbf{All-one gates.}
    Set the evidence-gate logits to $20$, yielding
    sigmoid values approximately equal to one.
    Retain the original task embeddings and
    evidence-availability masks.
\end{itemize}

For the mean-task-embedding and paired-task-swap
interventions, the task embedding is replaced before
the complete forward pass.
The modified embedding is processed by the trainable
task projection, and all task-conditioned evidence
gates are recomputed from the resulting representation.
These interventions therefore affect both the task
input to the branches and the gates generated from it.
In contrast, the fixed-mean-gates intervention retains
the original task embeddings and replaces only the
gate modules.

The task-embedding swaps are
T1/T2, T3/T4, T5/T6, T7/T9, and T8/T10.
All mappings are bidirectional.
The swaps involving T7/T9 and T8/T10 cross task
configurations; they are embedding interventions rather
than benchmark same-scene task pairs.

We evaluate 1,224 seen-task image--task pairs
containing 7,141 candidate decisions and
689 unseen-task pairs containing 4,571 candidate
decisions.
Candidate Tier Change denotes the percentage of
candidate predictions that differ from the Normal
condition for the same seed.
It measures prediction sensitivity, rather than
agreement with ground-truth suitability transitions.
Results are reported as the mean and sample standard
deviation over seeds 7, 19, and 31.

As shown in \cref{tab:task_gate_intervention},
replacing the task embedding substantially reduces
suitability prediction performance.
The mean-task-embedding intervention reduces Macro-F1
by 15.30 percentage points on seen tasks and
7.33 points on unseen tasks.
Paired task swaps reduce Macro-F1 by 20.60 and
5.08 points, respectively.
These results demonstrate sensitivity to the task
representation through its combined effects on
branch inputs and evidence gates.

Replacing task-specific gates with their fixed mean
has a smaller effect:
Macro-F1 decreases by 0.22 and 0.35 percentage points
on seen and unseen tasks, respectively.
Only 3.54\% and 3.24\% of candidate predictions change.
In comparison, all-one gates reduce Macro-F1 by
4.80 and 4.58 percentage points.

\begin{table*}[t]
    \centering
    \caption{
        Additional routing comparisons on the validation set.
        Fixed coefficients are listed in
        Functional/Visual--State/Relation order for Core;
        Ready uses the reversed order.
        Shared assigns one to all evidence groups.
        Results are percentages, reported as
        mean $\pm$ sample standard deviation over three seeds.
    }
    \label{tab:supp_routing_variants}
    \small
    \begin{tabular*}{\textwidth}{
        @{\extracolsep{\fill}}lcc@{}
    }
        \toprule
        Routing
        & Macro-F1
        & Tier-2 F1 \\
        \midrule
        Shared
        & $75.67 \pm 0.30$
        & $53.22 \pm 0.85$ \\
        Routed (main paper; $0.8808/0.1192$)
        & $74.77 \pm 0.88$
        & $51.42 \pm 1.98$ \\
        Learned routing
        & $75.48 \pm 0.26$
        & $53.01 \pm 0.93$ \\
        Fixed $0.7/0.3$
        & $75.65 \pm 0.48$
        & $52.96 \pm 1.14$ \\
        Fixed $1.0/0.0$ (approx.)
        & $70.47 \pm 0.65$
        & $41.22 \pm 1.59$ \\
        \bottomrule
    \end{tabular*}
\end{table*}

Under these interventions, variation among the learned
task-specific gates has a smaller marginal effect
than replacing the task embeddings.
The larger performance decrease with all-one gates
also indicates that removing learned evidence
attenuation is more disruptive than replacing
task-specific gates with their mean.

\subsection{Additional Routing Variants}
\label{sec:supp_routing_variants}

We compare additional evidence-routing variants within
the same hierarchical Core--Ready architecture.
These routing coefficients are branch-specific scalar
multipliers and are distinct from the task-conditioned
feature-wise evidence gates.
All variants retain the task-conditioned gates.

The routing coefficients separately scale
Functional/Visual evidence and State/Relation evidence
for each branch.
Shared assigns a coefficient of one to every evidence
group in both branches.
For a fixed complementary setting $(a,b)$, the Core
branch uses coefficients $(a,b)$ for
Functional/Visual and State/Relation evidence,
respectively, while the Ready branch uses $(b,a)$.

We evaluate fixed settings of $(0.7,0.3)$ and
approximately $(1,0)$.
The $(0.7,0.3)$ setting introduces a moderate
complementary preference, whereas the $(1,0)$ setting
approximately suppresses State/Relation evidence in
Core and Functional/Visual evidence in Ready.

Each coefficient is parameterized by a sigmoid.
For the fixed $(0.7,0.3)$ variant, the logits are set to
$\pm\log(0.7/0.3)$.
The approximate $(1,0)$ variant uses logits of
$\pm20$, producing coefficients of approximately
$1$ and $2.06\times10^{-9}$.
All fixed-routing logits remain frozen during training.

The Routed result reported in the main paper uses
fixed logits of $\pm2$, corresponding to actual
coefficients of approximately $(0.8808,0.1192)$
in Core and the reversed coefficients in Ready.
We distinguish this configuration from the exact
$(0.7,0.3)$ variant below.

For learned routing, the four logits are independently
trainable.
They are initialized at $+2$ for Core
Functional/Visual evidence and Ready State/Relation
evidence, and at $-2$ for the complementary routes.
The learned coefficients are not constrained to sum
to one within either branch.

All variants use the same final data manifest,
cached Functional, Visual, State, and Relation inputs,
task representations, hidden width of 128,
supervision, and decoder.
Training uses AdamW for 15 epochs with a learning rate
of $10^{-4}$, weight decay of $0.01$, and gradient
clipping at $1.0$.
For each seed, we select the checkpoint with the
lowest validation loss,
$\mathcal{L}_{\mathrm{core}}+\mathcal{L}_{\mathrm{ready}}$.
Test performance is not used for checkpoint selection.
The additional runs use deterministic CPU execution
with one PyTorch thread per seed.
We report validation results over seeds 7, 19, and 31.
The reasoning-design comparison in main-paper
\cref{tab:reasoning_design} and all comparisons
in this subsection use validation data with
ground-truth semantic evidence and frozen visual
features.
This differs from the Expert-setting test
evaluations used for the evidence-factor ablations.

As shown in \cref{tab:supp_routing_variants},
Shared, learned routing, and the fixed
$0.7/0.3$ variant have similar mean validation
performance.
The differences are small relative to the observed
variation across seeds.
We do not interpret these comparisons as evidence
of statistical equivalence or a significant advantage.

At the selected learned checkpoints, the mean
coefficients are $0.8659 \pm 0.0016$ for Core
Functional/Visual evidence,
$0.1297 \pm 0.0023$ for Core State/Relation evidence,
$0.1356 \pm 0.0027$ for Ready Functional/Visual evidence,
and $0.8644 \pm 0.0030$ for Ready State/Relation evidence.
The learned values therefore remain close to their
initial complementary preferences.

In contrast, the approximate $1.0/0.0$ setting reduces
Macro-F1 and Tier-2 F1 by 5.20 and 12.00 percentage
points relative to Shared.
Thus, under the evaluated setting, strongly separating
the evidence groups between branches harms performance,
while moderate reweighting provides no clear improvement
over Shared.
We retain Shared as the final SituFit configuration.

\section{Additional Paired Sensitivity Results}
\label{sec:supp_paired}

\begin{table*}[t]
    \centering
    \small
    \caption{
        Class-wise transition prediction on task-change
        pairs. All scores are percentages.
        Trainable models report mean $\pm$ sample
        standard deviation over three seeds;
        MLLMs are evaluated once.
        Ground-truth supports are 275 Improved,
        1,627 Unchanged, and 630 Degraded comparisons.
    }
    \label{tab:supp_task_change_results}
    \begin{tabular*}{\textwidth}{
        @{\extracolsep{\fill}}lcccc@{}
    }
        \toprule
        Model
        & Improved F1
        & Unchanged F1
        & Degraded F1
        & Transition Macro-F1 \\
        \midrule
        Ordinal baseline
        & $56.1 \pm 8.1$
        & $81.9 \pm 1.6$
        & $56.2 \pm 5.4$
        & $64.7 \pm 5.0$ \\
        TaskCLIP (adapted)
        & $29.9 \pm 25.3$
        & $77.4 \pm 0.9$
        & $65.3 \pm 3.4$
        & $57.5 \pm 9.3$ \\
        Afford-X (adapted)
        & $49.8 \pm 7.7$
        & $78.2 \pm 0.3$
        & $63.7 \pm 0.7$
        & $63.9 \pm 2.5$ \\
        GPT-6.1 Sol
        & 58.8 & 76.4 & 65.4 & 66.8 \\
        Claude Sonnet 5.5
        & 66.8 & 78.2 & 56.8 & 67.3 \\
        Gemini 3.8 Flash
        & 68.1 & 79.5 & 60.8 & 69.5 \\
        SituFit
        & $66.3 \pm 2.6$
        & $81.8 \pm 0.9$
        & $67.5 \pm 2.1$
        & $71.9 \pm 1.0$ \\
        \bottomrule
    \end{tabular*}
\end{table*}

\begin{table*}[t]
    \centering
    \small
    \caption{
        Class-wise transition prediction on scene-change
        pairs. All scores are percentages.
        Trainable models report mean $\pm$ sample
        standard deviation over three seeds;
        MLLMs are evaluated once.
        Ground-truth supports are 25 Improved,
        861 Unchanged, and 67 Degraded comparisons.
    }
    \label{tab:supp_scene_change_classwise}
    \begin{tabular*}{\textwidth}{
        @{\extracolsep{\fill}}lcccc@{}
    }
        \toprule
        Model & Improved F1 & Unchanged F1
        & Degraded F1 & Transition Macro-F1 \\
        \midrule
        Ordinal baseline
        & $4.1 \pm 3.8$ & $93.3 \pm 0.3$
        & $34.3 \pm 9.8$ & $43.9 \pm 4.3$ \\
        TaskCLIP (adapted)
        & $2.7 \pm 1.1$ & $87.9 \pm 1.0$
        & $26.3 \pm 4.6$ & $39.0 \pm 1.5$ \\
        Afford-X (adapted)
        & $6.6 \pm 0.4$ & $89.1 \pm 1.2$
        & $22.6 \pm 2.4$ & $39.5 \pm 1.1$ \\
        GPT-6.1 Sol
        & 13.0 & 90.1 & 38.4 & 47.2 \\
        Claude Sonnet 5.5
        & 2.8 & 91.1 & 19.8 & 37.9 \\
        Gemini 3.8 Flash
        & 5.9 & 91.8 & 43.7 & 47.1 \\
        SituFit
        & $8.3 \pm 7.2$ & $92.6 \pm 0.5$
        & $40.5 \pm 3.9$ & $47.1 \pm 3.8$ \\
        \bottomrule
    \end{tabular*}
\end{table*}

We evaluate suitability transitions under changes
in task instructions and scene conditions.
For a corresponding candidate with ground-truth tiers
$Y_A$ and $Y_B$, the transition is Improved when
$Y_B < Y_A$, Unchanged when $Y_B = Y_A$, and
Degraded when $Y_B > Y_A$.
Predicted transitions are obtained by applying the
same rule to the predicted tiers at the two endpoints.
Transition Macro-F1 is the unweighted mean of the
F1 scores for these three transition classes.

\subsection{Task-Change Pairs}
\label{sec:supp_task_change_results}

\paragraph{Evaluation protocol.}
Task-change evaluation uses 462 same-scene task pairs,
yielding 2,532 candidate comparisons.
Each pair preserves the RGB image and candidate set
while changing the task instruction.
The comparison direction follows a predefined
ordering of the two tasks.
Reversing this ordering exchanges the Improved and
Degraded classes while preserving Transition Macro-F1
and Unchanged F1.

\paragraph{Class-wise results.}
\Cref{tab:supp_task_change_results} reports the
class-wise transition scores.
SituFit achieves 66.3\% Improved F1 and 67.5\%
Degraded F1, compared with 56.1\% and 56.2\%
for the ordinal baseline.
These correspond to gains of 10.2 and 11.3
percentage points, respectively.
SituFit also obtains the highest Degraded F1
among the evaluated models.
Its Unchanged F1 of 81.8\% is close to the
ordinal baseline's 81.9\%.

These results show gains in recognizing both
improvements and degradations under task changes,
with comparable performance on unchanged transitions.
SituFit's Transition Macro-F1 exceeds the ordinal
baseline by 7.2 percentage points and the strongest
competing model, Gemini 3.8 Flash, by 2.4 points.

\subsection{Controlled Scene-Change Pairs}
\label{sec:supp_scene_change_results}

\paragraph{Evaluation protocol.}
Scene-change evaluation uses 139 controlled scene
pairs and 953 candidate comparisons.
Each pair preserves the task and candidate identities
while varying object states, relations, or both.
The held-out support includes 83 seen-task pairs
and 56 unseen-task pairs.
These contain 651 and 302 candidate comparisons,
respectively.
Across the two splits, 92 candidate comparisons
have a ground-truth tier change and 861 remain
unchanged.

\paragraph{Overall transition results.}
\Cref{tab:supp_scene_change_classwise} reports
class-wise F1 and Transition Macro-F1.
SituFit achieves 47.1\% Transition Macro-F1,
exceeding the strongest competing trainable model,
the ordinal baseline, by 3.2 percentage points.
Its score is comparable to GPT-6.1 Sol and
Gemini 3.8 Flash.
SituFit obtains 92.6\% Unchanged F1, compared
with 93.3\% for the ordinal baseline.

\paragraph{Suitability improvements.}
Of the 953 candidate comparisons, 25 are Improved,
67 are Degraded, and 861 are Unchanged.
The Improved class therefore accounts for only
2.6\% of the comparisons.
SituFit achieves 8.3\% Improved F1, showing limited
sensitivity to suitability improvements despite its
high Unchanged F1.
Reporting both Transition Macro-F1 and class-wise
scores helps characterize performance on the
less frequent suitability-changing transitions.

\begin{table*}[t]
    \centering
    \small
    \caption{
        Ground-truth transition counts by scene-change
        type. Transition counts refer to corresponding
        candidate comparisons.
    }
    \label{tab:supp_scene_factor_support}
    \begin{tabular*}{\textwidth}{
        @{\extracolsep{\fill}}lrrrrr@{}
    }
        \toprule
        Variation & Pairs & Candidate comparisons
        & Improved & Unchanged & Degraded \\
        \midrule
        State-only    & 48 & 316 & 18 & 260 & 38 \\
        Relation-only & 54 & 397 & 2  & 384 & 11 \\
        Mixed         & 37 & 240 & 5  & 217 & 18 \\
        \midrule
        Total         & 139 & 953 & 25 & 861 & 67 \\
        \bottomrule
    \end{tabular*}
\end{table*}

\begin{table*}[t]
    \centering
    \small
    \caption{
        Scene-change transition prediction by variation
        type. Scores are percentages, reported as
        mean $\pm$ sample standard deviation over
        seeds 7, 19, and 31.
    }
    \label{tab:supp_scene_factor_results}
    \begin{tabular*}{\textwidth}{
        @{\extracolsep{\fill}}llcccc@{}
    }
        \toprule
        Variation & Model & Improved F1 & Unchanged F1
        & Degraded F1 & Transition Macro-F1 \\
        \midrule
        State-only & Ordinal
        & $5.2 \pm 4.6$ & $89.9 \pm 0.8$
        & $44.3 \pm 14.9$ & $46.5 \pm 5.4$ \\
        & SituFit
        & $14.4 \pm 11.4$ & $89.2 \pm 0.7$
        & $53.7 \pm 5.1$ & $52.5 \pm 5.7$ \\
        \midrule
        Relation-only & Ordinal
        & $5.6 \pm 9.6$ & $96.9 \pm 0.2$
        & $34.4 \pm 4.9$ & $45.6 \pm 4.9$ \\
        & SituFit
        & $0.0 \pm 0.0$ & $96.4 \pm 0.1$
        & $38.6 \pm 3.6$ & $45.0 \pm 1.2$ \\
        \midrule
        Mixed & Ordinal
        & $0.0 \pm 0.0$ & $91.2 \pm 0.1$
        & $15.5 \pm 3.4$ & $35.6 \pm 1.1$ \\
        & SituFit
        & $0.0 \pm 0.0$ & $89.9 \pm 1.4$
        & $13.0 \pm 3.3$ & $34.3 \pm 1.4$ \\
        \bottomrule
    \end{tabular*}
\end{table*}

\paragraph{Results by variation type.}
Pairs are grouped using the intervention factor
recorded during generation.
The legacy context-only label is treated as
relation-only.
\Cref{tab:supp_scene_factor_support} reports the
evaluation support for each variation type.

\Cref{tab:supp_scene_factor_results} reports
transition prediction performance by variation type.
On state-only pairs, SituFit improves Transition
Macro-F1 by 6.0 percentage points and Degraded F1
by 9.4 points over the ordinal baseline.
On relation-only pairs, its higher Degraded F1
is accompanied by zero Improved F1 and slightly
lower Unchanged F1, resulting in a lower
Transition Macro-F1.
Both models obtain zero Improved F1 on mixed pairs.
The limited Improved support, particularly the
two relation-only and five mixed comparisons,
should be considered when interpreting these scores.

\section{Qualitative Results and Failure Analysis}
\label{sec:supp_qualitative}

We examine six purposefully selected examples of suitability
changes and invariances under task and scene changes.
All displayed predictions use the Expert setting and seed~7.
Success requires the predicted tier to match the ground truth at
both endpoints, rather than only the transition direction.
Scene pairs retain their predefined A-to-B ordering.
These examples illustrate individual prediction behaviors;
their frequency is characterized by the quantitative evaluations,
not by the distribution of the selected examples.

\subsection{Representative Predictions}
\label{sec:supp_representative_predictions}

\begin{figure*}[t]
    \centering
    \includegraphics[width=\textwidth]{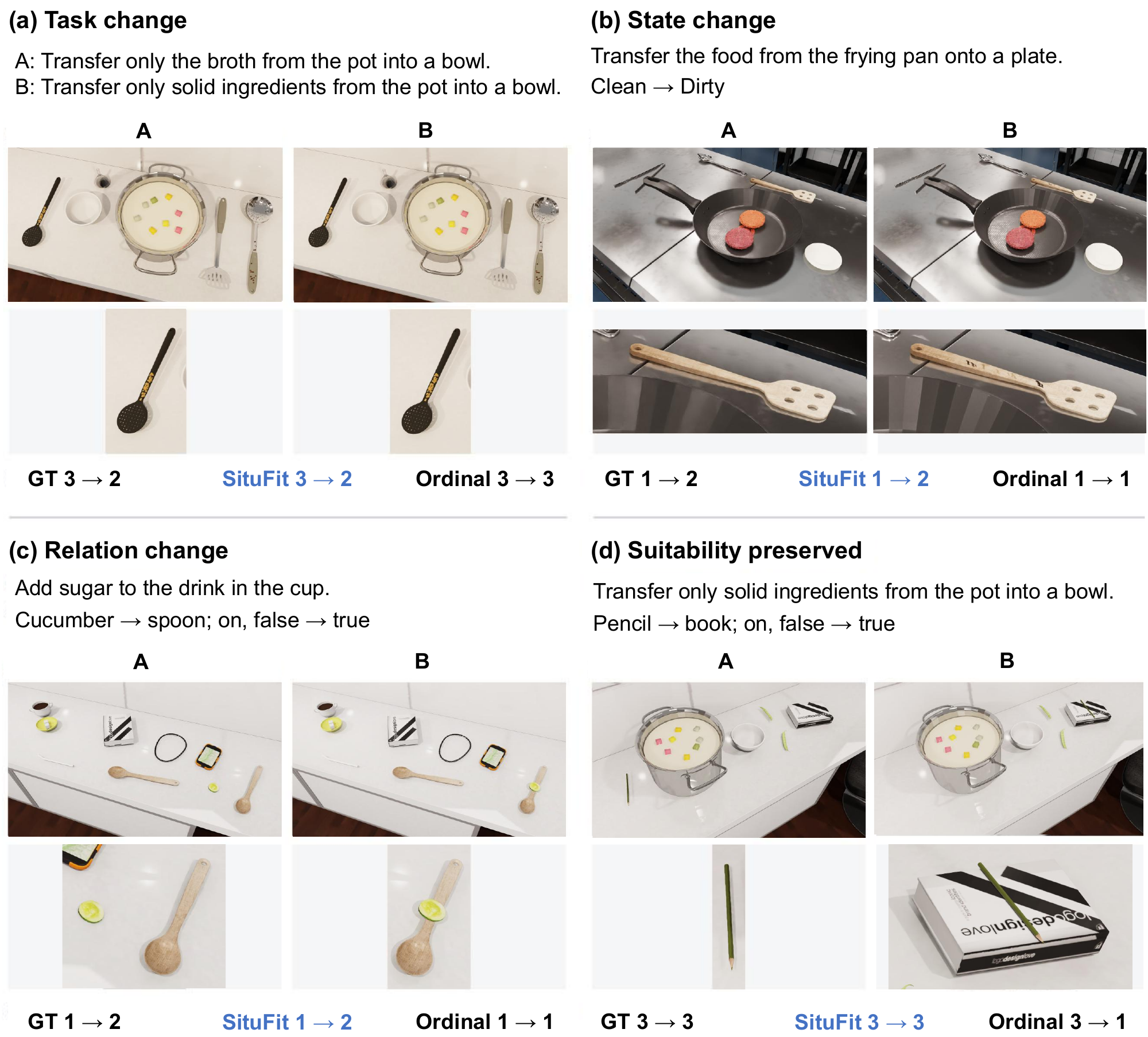}
    \caption{
        Selected qualitative predictions in the Expert setting,
        seed~7. Sequences follow endpoint A to B; lower tier
        numbers indicate higher suitability.
        (a) TAS-003, sieve: transfer broth only versus solid
        ingredients only (T3$\rightarrow$T4).
        GT $3\rightarrow2$, SituFit $3\rightarrow2$,
        Ordinal $3\rightarrow3$.
        (b) STA-004, spatula: transfer food from a frying pan
        onto a plate (T7), clean to dirty.
        GT $1\rightarrow2$, SituFit $1\rightarrow2$,
        Ordinal $1\rightarrow1$.
        (c) MIS-004, wooden spoon: add sugar to the drink
        in the cup (T10); cucumber$\rightarrow$spoon,
        \texttt{on}: false to true.
        GT $1\rightarrow2$, SituFit $1\rightarrow2$,
        Ordinal $1\rightarrow1$.
        (d) INV-002, colored pencil: transfer solid ingredients
        into a bowl (T4); pencil$\rightarrow$book,
        \texttt{on}: false to true.
        GT $3\rightarrow3$, SituFit $3\rightarrow3$,
        Ordinal $3\rightarrow1$.
    }
    \label{fig:supp_representative_predictions}
\end{figure*}

\paragraph{Task-dependent suitability.}
In \cref{fig:supp_representative_predictions}(a), the same sieve
is labeled Tier~3 for transferring broth and Tier~2 for transferring
solid ingredients (TAS-003).
SituFit predicts $3\rightarrow2$, matching both endpoint labels,
whereas the ordinal baseline predicts $3\rightarrow3$.
The image and candidate set remain fixed, so this example
illustrates different suitability judgments under different tasks.

\paragraph{State and relation changes.}
In \cref{fig:supp_representative_predictions}(b), a spatula
changes from clean to dirty under a fixed food-transfer task
(STA-004).
Its ground-truth tier changes from $1\rightarrow2$.
SituFit matches both labels, whereas the ordinal baseline
predicts $1\rightarrow1$.
In panel~(c), a cucumber slice is placed on a wooden spoon
under the unseen task of adding sugar to a drink (MIS-004).
The directed relation cucumber$\rightarrow$spoon changes
from \texttt{on}=false to \texttt{on}=true, and the
spoon's ground-truth tier changes from $1\rightarrow2$.
SituFit predicts $1\rightarrow2$, matching both endpoint labels,
whereas the ordinal baseline predicts $1\rightarrow1$.

\paragraph{Suitability-preserving changes.}
In \cref{fig:supp_representative_predictions}(d), a colored
pencil is placed on a hardback book while the task remains
transferring solid ingredients (INV-002).
The evaluated pencil's ground-truth tier remains $3\rightarrow3$.
SituFit preserves both endpoint labels, while the ordinal
baseline predicts $3\rightarrow1$, introducing a spurious
suitability improvement.
This example illustrates that a visible relation change need
not change a candidate's suitability for a fixed task.

\makeatletter
\setlength{\@fptop}{0pt}
\setlength{\@dblfptop}{0pt}
\makeatother

\begin{figure*}[!t]
    \centering
    \includegraphics[width=\textwidth]{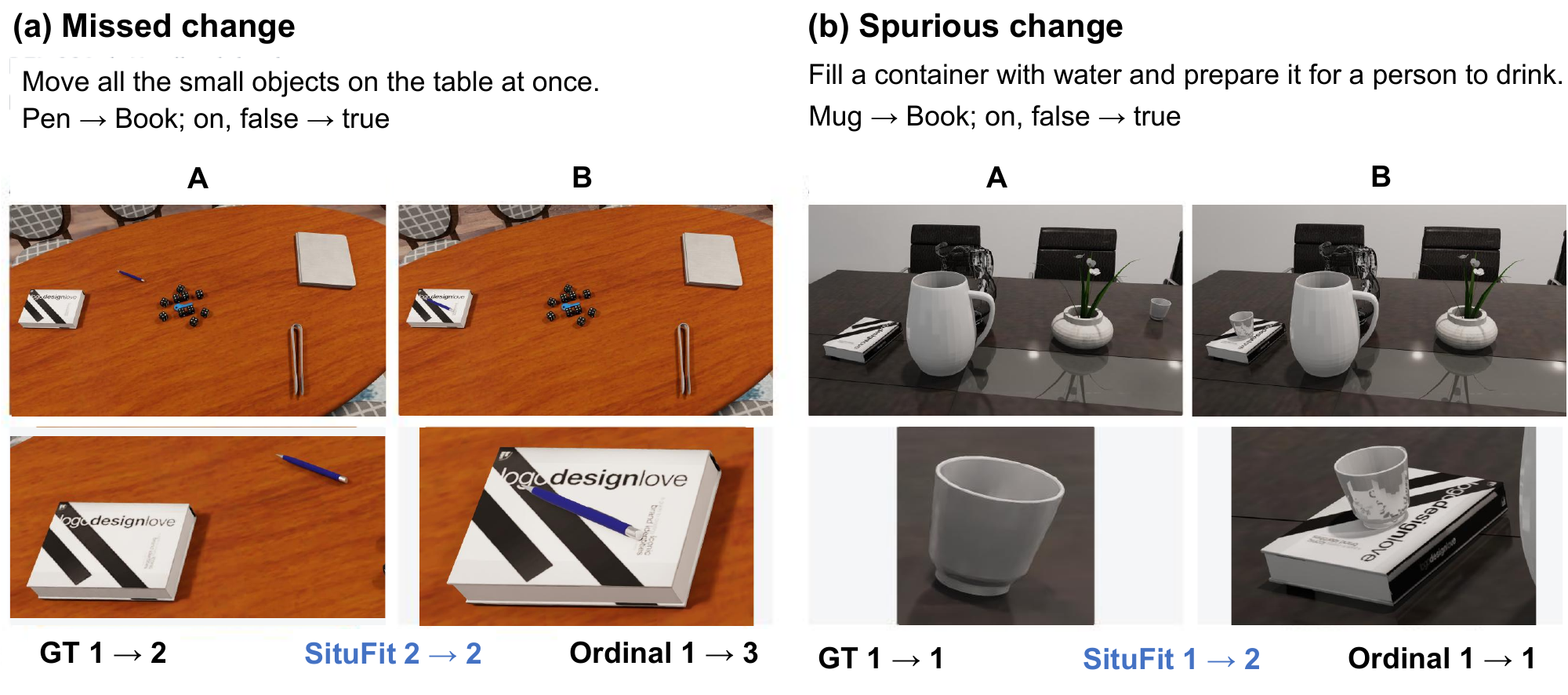}
    \caption{
        Failure cases in the Expert setting, seed~7.
        Sequences retain the predefined A-to-B direction.
        (a) REL-001, evaluated candidate: hardback book.
        Task: move all small objects on the table at once
        (T5); pen$\rightarrow$book, \texttt{on}: false to true.
        GT $1\rightarrow2$, SituFit $2\rightarrow2$,
        Ordinal $1\rightarrow3$.
        (b) SPU-004, evaluated candidate: mug.
        Task: prepare drinking water (T2);
        mug$\rightarrow$book, \texttt{on}: false to true.
        GT $1\rightarrow1$, SituFit $1\rightarrow2$,
        Ordinal $1\rightarrow1$.
    }
    \label{fig:supp_failure_cases}
\end{figure*}

\subsection{Failure Cases}
\label{sec:supp_failure_cases}

\paragraph{Missed suitability changes.}
In \cref{fig:supp_failure_cases}(a), the evaluated candidate
is a hardback book under the task of moving all small
objects on the table at once (REL-001).
A pen is placed on the book, changing the directed relation
pen$\rightarrow$book from \texttt{on}=false to \texttt{on}=true.
The book's ground-truth tier changes from $1\rightarrow2$,
but SituFit predicts $2\rightarrow2$, missing the annotated
change and assigning an incorrect tier at endpoint~A.
The ordinal baseline predicts $1\rightarrow3$; it captures
the degradation direction but assigns an incorrect tier
at endpoint~B.

\paragraph{Spurious suitability changes.}
In \cref{fig:supp_failure_cases}(b), the evaluated candidate
is a mug under the task of preparing drinking water
(SPU-004).
The mug is placed on a hardback book, changing the
directed relation mug$\rightarrow$book from
\texttt{on}=false to \texttt{on}=true.
The mug's ground-truth tier remains $1\rightarrow1$.
SituFit predicts $1\rightarrow2$, whereas the ordinal baseline
preserves the correct endpoint labels.
Thus, SituFit can also predict a suitability change when
the annotated tier remains unchanged.

These examples illustrate missed and spurious
transitions. We do not attribute errors to individual
components because their intermediate outputs
were not inspected.

\end{document}